\documentclass{article} 
\usepackage{iclr2027_conference,times}

\usepackage{amsmath,amsfonts,bm}

\def\eqref#1{equation~\ref{#1}}

\def\1{\bm{1}}

\def\rva{{\mathbf{a}}}
\def\rvb{{\mathbf{b}}}
\def\rvc{{\mathbf{c}}}

\def\rvu{{\mathbf{i}}}

\def\rvl{{\mathbf{l}}}

\def\rvu{{\mathbf{u}}}

\def\rvx{{\mathbf{x}}}

\def\rmA{{\mathbf{A}}}

\DeclareMathAlphabet{\mathsfit}{\encodingdefault}{\sfdefault}{m}{sl}
\SetMathAlphabet{\mathsfit}{bold}{\encodingdefault}{\sfdefault}{bx}{n}

\usepackage{hyperref}
\usepackage{url}
\usepackage{multirow} 
\usepackage{algorithm}
\usepackage{algorithmic}
\usepackage[labelformat=simple]{subcaption}

\usepackage{pifont}
\usepackage{wrapfig}
\usepackage{enumitem}
\usepackage{xcolor}         
\usepackage{nicefrac}       
\usepackage{graphicx}
\usepackage{booktabs}
\usepackage{amsmath}
\usepackage{amssymb}
\usepackage{mathtools, thm-restate}
\usepackage{amsthm}
\usepackage{multirow}

\theoremstyle{definition}

\newtheorem{corollary}{Corollary}
\newtheorem{remark}{Remark}
\usepackage[capitalise]{cleveref}
\crefname{appendix}{Appendix}{Appendices}
\Crefname{appendix}{Appendix}{Appendices}

\title{Learning to Control Feasibility--Objective Trade-off for Integer Linear Programs}

\author{Tae-Hoon Lee \& Min-Soo Kim \\
School of Computing \\
Korea Advanced Institute of Science and Technology \\
Daejeon, Republic of Korea \\
\texttt{\{th.lee,minsoo.k\}@kaist.ac.kr}
}

\iclrfinalcopy 
\begin{document}

\maketitle
\fancyhead{}
\renewcommand{\headrulewidth}{0pt}

\begin{abstract}

Solution predictors for integer linear programs (ILP) struggle to balance feasibility against objective quality, and no existing method learns to control this trade-off at inference.
We introduce LibrAx, an unsupervised solution predictor that exposes this trade-off as a spectrum controllable at inference: a single forward pass yields the spectrum.
Unlike soft-constrained losses, its semi-hard constrained loss keeps the penalty bounded.
On the Very Hard tier of Distributional MIPLIB, LibrAx achieves better primal gaps than existing ILP solution predictors on two of three domains. 
On the unseen, harder tier, it achieves better primal gaps on all three domains, with its relative advantage becoming more pronounced.
LibrAx also attains 100\% feasibility across all six main benchmark datasets, indicating that it balances objective quality and feasibility.




\end{abstract}

\section{Introduction} \label{sec:intro}

Combinatorial optimization\,(CO) underlies many real-world problems such as pickup-and-delivery routing~\citep{mapdp}, chip design~\citep{mirhoseini2021graph}, and job shop scheduling~\citep{kotary2022fast}.
CO aims to optimize an objective function subject to constraints~\citep{mazyavkina2021reinforcement}; when the objective and constraints are linear and the variables are required to be integers, the problem is an integer linear program\,(ILP)~\citep{bertsimas1997introduction}.
ILP is NP-hard in general~\citep{nemhauser1988integer}: the integrality requirement makes the feasible set discrete, and the search space grows combinatorially with problem size~\citep{floudas1995nonlinear}.

In practice, instances from the same application share recurring structure, which machine learning\,(ML) can learn once and exploit repeatedly~\citep{ml4co_comp}.
One line of ML work for ILP trains models that assist exact solvers, e.g., for cut selection~\citep{tang2020reinforcement, paulus2022learning}, branching~\citep{khalil2016learning, kuang2024rethinking}, or node selection~\citep{he2014learning, labassi2022learning}.
Another line trains a \emph{solution predictor} that directly outputs a candidate solution~\citep{nair2020solving, PAS, huang2024contrastive, kdd_complete, liu2025apollo, iclr_complete}.
Since a predicted solution can warm-start an exact solver~\citep{nair2020solving}, the two lines are complementary.
When numerous instances must be solved repeatedly under short time limits~\citep{chen2023end}, obtaining high-quality solutions fast matters more than proving optimality~\citep{canturk2024scalable}.
We therefore focus on solution prediction, where speed and quality are decisive.


Most existing solution predictors are supervised, trained to imitate precomputed near-optimal target solutions~\citep{nair2020solving, yoon2022confidence, PAS, huang2024contrastive, canturk2024scalable, kdd_complete}.
The predictor is trained to minimize prediction error against the targets---to mimic given solutions rather than to solve the problem---so low imitation error need not translate into high solution quality~\citep{iclr_complete}.
Moreover, collecting such targets is itself costly, and on hard instances they cannot be certified optimal under practical time limits~\citep{huang2024distributional}.
Recent work instead trains the predictor in an unsupervised manner, directly optimizing the ILP objective so that the loss aligns with the optimization goal without labels~\citep{iclr_complete}.

Despite this progress, the existing unsupervised method~\citep{iclr_complete} struggles to balance two competing goals: optimizing the objective and satisfying the constraints.
Since improving the objective pulls predictions toward the constraint boundary, the challenge lies in retaining feasibility while pursuing it.
This method combines the two goals on an equal footing into a \emph{soft-constrained loss}---the objective plus a weighted violation penalty---which has two limitations.
First, the feasibility--objective trade-off is fixed during training with no way to steer it at inference, even though the appropriate trade-off varies across instances.
Second, feasibility is enforced only by letting the penalty term outweigh the objective term: a small penalty weight yields infeasible predictions, while a large one risks letting the unbounded penalty dominate the loss function---a \emph{penalty-weight dilemma}.


We introduce \textbf{Libr}$\rmA\rvx$, whose name evokes \emph{Libra} weighing feasibility\,($\rmA\rvx \le \rvb$) against the objective for ILP.
LibrAx is an unsupervised ILP solution predictor that makes the feasibility--objective trade-off controllable at inference, with a graph neural network\,(GNN) architecture designed around active-constraint structure.
The main contributions of our work are as follows:
\vspace{-0.1cm}
\begin{itemize}[leftmargin=*,itemsep=2pt,topsep=2pt]    
    \item We expose the feasibility--objective trade-off as a spectrum controllable at inference: one forward pass generates the spectrum, and sweeping it absorbs trade-off shifts without retraining. To the best of our knowledge, LibrAx is the first ILP solution predictor to learn such control.
    \item We propose a \emph{semi-hard constrained loss} that bypasses the penalty-weight dilemma by keeping the penalty scale bounded for any penalty weight, yet retains an exactness guarantee. The shape of its violation-aware gate further allows the strictness toward violations to be adjusted without changing the penalty-weight scale.
    \item We design the \emph{Active-Constraint\,(AC) layer}, motivated by the active-constraint structure that LP-guided primal heuristics exploit. Its message passing can approximate the operator that recovers such intersections, and the layer empirically accelerates training convergence.

\end{itemize}
\vspace{-0.1cm}
Across three domains at two hardness tiers, LibrAx attains a lower primal gap than existing solution predictors on five of six domain--tier combinations while maintaining 100\% feasibility, with $65.4\times$ faster prediction on average.
Warm-starting Gurobi with LibrAx's predictions reduces its primal integral by $1.5\times$ on average, and by $3.8\times$ when combined with trust-region search, both relative to standalone Gurobi.


\section{Preliminaries}\label{sec:preliminary}
\subsection{Integer linear programming}\label{sec:ilp}

An integer linear program\,(ILP) can be formulated as $\min_{\rvx}\{\rvc^\top \rvx \mid \rmA\rvx \le \rvb,\ \rvl \le \rvx \le \rvu,\ \rvx \in \mathbb{Z}^n\}$, 
where $\rvx = (x_1, \dots, x_n)$ collects the $n$ variables,
$\rvc \in \mathbb{R}^n$ the objective coefficients,
$\rmA = (\rva_1, \dots, \rva_m)^\top \in \mathbb{R}^{m \times n}$ the constraint matrix with $m$ rows $\rva_k^\top$,
$\rvb \in \mathbb{R}^m$ the right-hand sides,
$[\rvl, \rvu]$ the variable bounds,
and $\rvx \in \mathbb{Z}^n$ the integrality requirement.
A solution $\rvx$ is feasible if it satisfies all constraints and integrality, and optimal if it minimizes $\rvc^\top \rvx$ among feasible solutions.

The integrality requirement makes ILP NP-hard\,\citep{berthold2006primal}.
A common remedy is the LP relaxation, which drops this requirement, though its solutions need not satisfy integrality.
A constraint $\rva_k^\top \rvx \le b_k$ is \emph{active} at $\rvx$ when it holds with equality.
If the feasible region is bounded and nonempty, an optimal LP solution exists, and at least one lies at a vertex that is an intersection of active constraints\,\citep{bertsimas1997introduction}.
While an ILP optimum need not lie at a vertex, LP-guided primal heuristics obtain integer solutions by searching around LP relaxation solutions\,\citep{berthold2006primal}; LibrAx builds the same premise into its GNN architecture.

\subsection{Unsupervised loss functions for ILP}\label{sec:loss-prelim}

Unsupervised approaches for ILP train a solution predictor without labels, minimizing a loss over its predicted solution $\hat{\rvx} \in \mathbb{R}^n$.
The loss combines two goals: an \emph{objective term} $\mathcal{J}(\hat{\rvx})$ reflecting the ILP objective $\rvc^\top\hat{\rvx}$, and a \emph{penalty term} $\mathcal{P}(\hat{\rvx}; \gamma) \ge 0$ that vanishes exactly when $\hat{\rvx}$ satisfies the constraints, with penalty weight $\gamma > 0$.
How a loss weighs these two terms defines its behavior, which we express with a gate $\omega \in [0,1]$ on the objective term,
\begin{equation}\label{eq:abstract-loss}
    \mathcal{L} = \omega\,\mathcal{J}(\hat{\rvx}) + \mathcal{P}(\hat{\rvx}; \gamma).
\end{equation}
A \emph{soft-constrained} loss keeps the objective always active, $\omega=1$, as adopted in unsupervised learning for ILP\,\citep{iclr_complete}.
In effect, such losses treat feasibility as one goal among many, even though it is a requirement to be ultimately met.
They enforce feasibility by letting the penalty term overwhelm the objective term, which requires a sufficiently large $\gamma$ and lets the penalty scale grow without bound.
At the other extreme, a loss can mirror the ILP directly by nullifying the objective whenever a constraint is violated, which we call a \emph{hard-constrained} loss, $\omega = \mathbb{I}[\,\mathcal{P}(\hat{\rvx}; \gamma)=0\,]$.
Its gate enforces feasibility exactly, but the $0/1$ switch erases the objective gradient on every infeasible point.
Our \emph{semi-hard constrained} loss lies between these two extremes, with a continuous gate to retain a usable objective gradient while pursuing feasibility at a bounded penalty scale.

\section{Methodology}\label{sec:Methodology}
\vspace{-0.2cm}

\begin{figure}[h]
    \vspace{-0.1cm}
  \centering
  \includegraphics[width=0.96\textwidth]{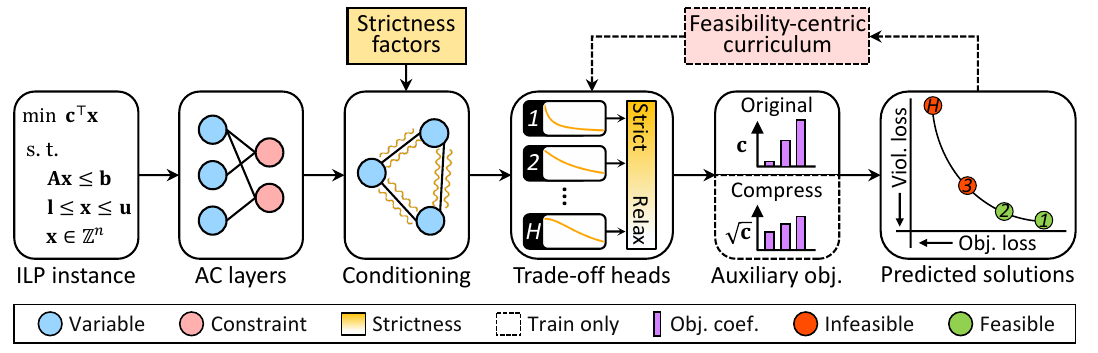}
  \vspace{-0.2cm}
  \caption{An overview of LibrAx.}
  \vspace{-0.2cm}
  \label{fig:overview}
\end{figure}

\Cref{fig:overview} presents an overview of LibrAx.
Given an ILP instance as a bipartite graph, LibrAx computes variable embeddings via Active-Constraint\,(AC) layers.
These embeddings are then conditioned on $H$ strictness factors that control how strictly constraints are enforced.
Each trade-off head $h \in \{1,\dots,H\}$ judges its prediction $\hat{\rvx}^{(h)}$ at a different strictness level, set by the shape of its gate.
To facilitate training, we augment the objective with a compressed form and adopt a feasibility-centric curriculum that gradually introduces the objective and integrality terms before intensifying the feasibility requirement.
At inference, LibrAx sweeps the trade-off spectrum in a single forward pass and selects the best solution among the resulting candidates.
We defer all proofs to \Cref{apdx:proofs}.

\vspace{-0.05cm}
\subsection{Active-constraint GNN architecture} \label{sec:AC-GNN}
\vspace{-0.05cm}
\subsubsection{Active-constraint layer} \label{sec:AC-layer}
\vspace{-0.05cm}

Motivated by the premise from \Cref{sec:ilp}, we design a neural network layer whose message passing can approximate the recovery of a variable from its active constraints, which we call the Active-Constraint\,(AC) layer.
Further discussion on existing GNN architectures for ILP solution predictors is provided in \Cref{sec:related}.
For a given point $\rvx$, let $\mathcal{I}(\rvx) \subseteq \{1,\dots,m\}$ be the index set of active constraints at $\rvx$, i.e., those satisfied with equality, $\rva_k^\top \rvx = b_k$ for $k \in \mathcal{I}(\rvx)$.
We say constraint $k$ is incident to variable $x_i$ if $a_{ki} \neq 0$, and define $S_i = \{\, k \in \mathcal{I}(\rvx) : a_{ki} \neq 0 \,\}$.



\begin{restatable}{lemma}{scalaridentity}\label{lem:scalar-identity}
Fix a point $\rvx$ and a variable $x_i$ with $S_i \neq \emptyset$.
Then any weights $\{s_{ki}\}_{k=1}^{m}$ satisfying
\begin{equation}\label{eq:weights}
s_{ki} \in [0,1], \qquad \sum_{k=1}^{m} s_{ki} = 1, \qquad
s_{ki} = 0 \ \text{ for } k \notin S_i,
\end{equation}
recover $x_i$ from the remaining variables:
\begin{equation}\label{eq:identity}
x_i \;=\; \sum_{k \in S_i} \frac{s_{ki}}{a_{ki}}
\Bigl( b_k - \sum_{\substack{j=1 \\ j \neq i}}^{n} a_{kj}\, x_j \Bigr).
\end{equation}

\end{restatable}

\vspace{-0.2cm}

We lift \cref{eq:identity} to node embeddings $\{\vec{x}_i\}$.
The Active-Constraint layer maps $\{\vec{x}_i\}$ to $\{\vec{x}_i'\}$ by
\begin{equation}
\vec{b}_k' = \varphi(\vec{b}_k) - \sum_{j=1}^{n} a_{kj}\, \psi(\vec{x}_j),
\qquad
\vec{x}_i' = \phi\!\left( \vec{x}_i + \sum_{k:\, a_{ki}\neq 0} \frac{s_{ki}}{a_{ki}}\, \vec{b}_k' \right),
\quad \forall i,
\label{eq:ac-layer}
\end{equation}
where $\vec{b}_k \in \mathbb{R}^d$ is an embedding for the $k$-th
right-hand side, 
$\varphi, \psi, \phi: \mathbb{R}^d \to \mathbb{R}^d$ are learnable functions, 
and the weights $\{s_{ki}\}$ satisfy $s_{ki} \in [0,1]$ and $\sum_{k: a_{ki} \neq 0} s_{ki} = 1$; in practice, we compute them with a GAT-style attention over incident constraints~\citep{GAT}\,(see \Cref{apdx:Attention}).

\cref{eq:ac-layer} follows the standard message-passing form~\citep{MPNN}:
$\varphi$ transforms the right-hand-side embedding and $\psi$ transforms variable embeddings to form the message $\vec{b}_k'$;
$\sum_{k} \tfrac{s_{ki}}{a_{ki}}(\cdot)$ is the weighted aggregation over incident constraints;
and $\phi$ is the update function.

\begin{restatable}{proposition}{exactrealization}\label{prop:exact-realization}
There exists an instantiation of the AC layer~(\cref{eq:ac-layer}) that exactly realizes \cref{eq:identity}.
\end{restatable}
At $d=1$ with identity maps, the update reproduces \cref{eq:identity}, so the AC layer can approximate the operator of \Cref{lem:scalar-identity}\,(\Cref{apdx:Attention}).
For general $d$ and learnable functions, the layer can thus build on this structure rather than learning it from scratch.


\vspace{-0.05cm}
\subsubsection{Strictness conditioning} \label{sec:Strictness-condition}
\vspace{-0.05cm}

To let the model balance constraint satisfaction against objective quality, we condition the variable embeddings $\vec{x}_i$ on \emph{strictness factors} $\{\tau_h\}_{h=1}^{H}$, each a scalar $\tau_h \in [0,1]$ specifying how strictly constraints should be enforced.
During training the $\tau_h$ are learnable parameters, parametrized via a sigmoid to stay in $[0,1]$; at inference they are set to values sampled evenly over $[0,1]$\,(see \Cref{sec:inference-time-control}).
Each $\tau_h$ is projected to an embedding $\vec{p}_h = \mathrm{MLP}_{p}(\tau_h) \in \mathbb{R}^{d}$.

Since variables that share a constraint are coupled through it, adjusting one affects the others.
To model this coupling, we propagate information along a variable--variable graph connecting variables that co-occur in a constraint.
For each variable $i$, we compute coupling coefficients $e_{ij}^{(h)}$ with its neighbours $j$ and a strictness-specific embedding $\vec{x}_i^{(h)}$:
\vspace{-0.1cm}
\begin{equation}\label{eq:pref}
e_{ij}^{(h)} = \tanh\!\big( \vec{w}_u^\top \vec{x}_i + \vec{w}_v^\top \vec{x}_j + \vec{w}_p^\top \vec{p}_h \big),
\qquad
\vec{x}_i^{(h)} = \vec{x}_i + \mathrm{MLP}_{o}\!\left( \frac{1}{|\mathcal{N}(i)|} \sum_{j \in \mathcal{N}(i)} e_{ij}^{(h)}\, \vec{x}_j \right),
\end{equation}
where $\vec{w}_u, \vec{w}_v, \vec{w}_p$ are learnable vectors, 
and $\mathcal{N}(i) = \{\, j \neq i : \exists\, k \ \text{with}
\ a_{ki}\neq 0 \ \text{and} \ a_{kj}\neq 0 \,\}$.
The strictness term $\vec{w}_p^\top \vec{p}_h$ makes the same variable pair yield different coupling coefficients for different strictness factors. 
A shared decoder maps these embeddings to predicted values $\hat{x}_i^{(h)}=\sigma\big(\mathrm{MLP}_{\mathrm{dec}}(\vec{x}_i^{(h)})\big)$, where $\sigma$ is an activation function matching the variable domain\,(\Cref{apdx:Attention}).



\subsection{Learning the feasibility--objective trade-off} \label{sec:viol-gated-loss-design}
\vspace{-0.05cm}
\subsubsection{Semi-hard constrained loss}\label{sec:semi-hard-constrained}
\vspace{-0.05cm}

We introduce a semi-hard constrained loss that suppresses the objective and emphasizes feasibility as violations grow.
Since the ILP concerns integer solutions, we measure the loss at the rounded prediction.
However, rounding has zero gradient almost everywhere.
We therefore follow the straight-through estimator\,(STE)~\citep{bengio2013estimating, hubara2016binarized, van2017neural}, treating rounding as the identity in the backward pass: $\tilde{\rvx} = \hat{\rvx} + \mathrm{sg}\bigl[\mathrm{round}(\hat{\rvx}) - \hat{\rvx}\bigr]$, with $\mathrm{sg}[\cdot]$ the stop-gradient operator.
Given $\tilde{\rvx}$, we define its constraint violation and the violation-aware gate $\omega$ as
\begin{equation}\label{eq:viol-loss}
\mathcal{L}_{\mathrm{viol}}(\tilde{\rvx}) = \frac{1}{m}\sum_{k=1}^{m}\mathrm{ReLU}\!\left(\frac{\rva_k^\top\tilde{\rvx}-b_k}{\|\rva_k\|_2}\right), \qquad
u = \frac{\mathcal{L}_{\mathrm{viol}}}{\mathcal{L}_{\mathrm{viol}} + 1}, \qquad
\omega = \frac{1}{1 + \gamma\, u^{\alpha}} \in (0,1],
\end{equation}
where
$\mathcal{L}_{\mathrm{viol}} \ge 0$ measures how much $\tilde{\rvx}$ violates the linear constraints,
$\gamma > 0$ is the penalty weight, 
and the exponent $\alpha \ge 1$ controls how sharply the constraint violation is penalized.

For simplicity, we present the loss design below with the original form only, i.e., the original coefficients $\rvc$; a compressed form is instantiated identically in \Cref{sec:bi-form}.
We define the semi-hard constrained loss, incorporating the objective and integrality terms, as
\begin{equation}\label{eq:semi-hard-loss}
\mathcal{L}_{\mathrm{obj}}(\tilde{\rvx}) = \frac{\rvc^\top \tilde{\rvx}}{ \|\rvc\|_1},
\quad
\mathcal{L}_{\mathrm{int}}(\hat{\rvx}) = \frac{1}{n}\sum_{i=1}^{n}\big(1-|\cos(\pi\hat{x}_i)|\big),
\quad
\mathcal{L} = \mathrm{sg}[\omega]\, (\mathcal{L}_{\mathrm{obj}} + \lambda\mathcal{L}_{\mathrm{int}}) + (1 - \omega) ,
\end{equation}
where
$\mathcal{L}_{\mathrm{int}} \in [0, 1]$, weighted by $\lambda > 0$, vanishes at integers and peaks at half-integers.
As rounding via the STE resolves integrality, fractional predictions are guided toward the nearest integers rather than penalized as infeasible.
\cref{eq:abstract-loss} is recovered with $\mathcal{J} = \mathcal{L}_{\mathrm{obj}}$ and $\mathcal{P} = 1 - \omega$, up to the integrality term $\lambda \mathcal{L}_{\mathrm{int}}$ added for the integer domain.



The violation-aware gate $\omega$ prioritizes constraint satisfaction over the objective and integrality: as the violation grows, $\omega$ shrinks, down-weighting both terms and activating the penalty $1-\omega$.
The weight $\gamma$ shapes the gate: the gate fully opens as $\gamma\to0$ and becomes a $0/1$ switch as $\gamma\to\infty$.
\Cref{prop:exact-recovery} certifies that the loss defines a well-posed target aligned with the ILP objective:
\begin{restatable}{proposition}{exactrecovery}\label{prop:exact-recovery}
Consider the ILP form in \Cref{sec:ilp} with a nonempty feasible set $\mathcal{F} \subseteq \mathbb{Z}^n$ and the variable-bound box $B = [\rvl, \rvu] \supseteq \mathcal{F}$ with $\rvl, \rvu \in \mathbb{Z}^n$.
Let $\rvx^\star \in \arg\min_{\rvx\in\mathcal{F}} \rvc^\top \rvx$.
Define the offset loss $\mathcal{L}^\beta = \mathrm{sg}[\omega](\mathcal{L}_{\mathrm{obj}} - \beta + \lambda\mathcal{L}_{\mathrm{int}}) + (1-\omega) $, with all terms evaluated as in \cref{eq:viol-loss,eq:semi-hard-loss}.
There exist an offset $\beta$ and a finite threshold $\gamma_{\mathrm{thr}}$ such that for $\gamma > \gamma_{\mathrm{thr}}$, every minimizer of $\mathcal{L}^\beta$ over $\hat{\rvx} \in B$ rounds to a feasible solution attaining the optimal objective.
\end{restatable}
The offset $\beta$ is an analysis device for establishing a general exactness guarantee; for the unshifted loss in \cref{eq:semi-hard-loss}, \Cref{cor:beta0} establishes exactness under its stated condition\,($\mathcal{L}_{\mathrm{obj}}(\rvx^\star)<1$).
These exactness guarantees characterize what the loss minimizes rather than whether training reaches such a minimizer\,(\Cref{rem:integer-domain}).



\vspace{-0.1cm}
\subsubsection{Multi-head trade-off spectrum} \label{sec:viol-gated-head}
\vspace{-0.1cm}


To expose the feasibility--objective trade-off as a controllable spectrum, we instantiate the $H$ trade-off heads, each associated with a strictness factor $\tau_h$ and an exponent $\alpha_h$.
Head $h$ judges the prediction $\hat{\rvx}^{(h)}$ with the semi-hard loss in \cref{eq:semi-hard-loss} at its own $\alpha_h$.
All heads are trained jointly, and the total loss, which incorporates the compressed objective form and the warmup, appears in \cref{eq:warmup-ramp}.

An effective multi-head design should span from strict to relaxed enforcement: stricter heads penalize even small violations and favor feasibility, while more relaxed heads tolerate larger violation and favor objective quality.
Each head's strictness is governed by the exponent $\alpha$ through the slope of the gate $\omega$ as the violation approaches zero.
Writing $v = \mathcal{L}_{\mathrm{viol}}$ for brevity, we have, for small $v$,
\begin{equation}\label{eq:near-zero-slope}
u = \frac{v}{v+1} \approx v, \qquad
\omega = \frac{1}{1+\gamma u^{\alpha}} \approx \frac{1}{1+\gamma v^{\alpha}} \approx 1 - \gamma v^{\alpha}, \qquad
\frac{d\omega}{dv} \approx -\gamma\, \alpha\, v^{\alpha - 1}.
\end{equation}
As $v \to 0$, the slope ${d\omega}/{dv}$ vanishes for $\alpha > 1$, remains finite and nonzero only at $\alpha = 1$, and diverges for $\alpha < 1$.
A vanishing slope\,($\alpha > 1$) barely penalizes small violations, whereas a diverging slope\,($\alpha < 1$) produces an unbounded gradient that may destabilize training.
We therefore space the exponents evenly over $[1, \alpha_{\mathrm{ub}}]$.
\Cref{apdx:gate-alternatives} compares the alternative gate designs.
\Cref{apdx:gradient-stability} shows that the penalty gradient with respect to violation is bounded independently of $\gamma$, and extends this to its contribution to model-parameter gradients under a bounded-gradient assumption.

\vspace{-0.1cm}
\subsubsection{Auxiliary objective} \label{sec:bi-form}
\vspace{-0.1cm}

In practice, variables with large $|c_i|$ dominate the objective gradient, leaving weak signals for combinations of small-coefficient variables.
To tackle this, we introduce a \emph{compressed form} of the objective, $\rvc_{\mathrm{cmp}} = \mathrm{sign}(\rvc) \odot \sqrt{|\rvc|}$, which preserves sign and order while compressing the coefficient range.
The compressed form serves as an auxiliary training objective, aiding the primary task through shared representations~\citep{liebel2018auxiliary,liu2019self}.
We therefore instantiate a decoder $\mathrm{MLP}_{\mathrm{cmp}}$, identical to $\mathrm{MLP}_{\mathrm{dec}}$ but with separate parameters and trained with the same semi-hard loss under the compressed form, yielding $\hat{\rvx}_{\mathrm{cmp}}^{(h)}$; unmarked predictions $\hat{\rvx}^{(h)}$ continue to denote the output from the original form.
At inference, the compressed coefficients are no longer used: candidates from both decoders are retained and scored with the original objective\,(\Cref{sec:inference-time-control}).

\vspace{-0.1cm}
\subsubsection{Feasibility-centric curriculum} \label{sec:curriculum}
\vspace{-0.1cm}

Optimizing the objective and satisfying constraints compete from the outset, so learning both at once from scratch is unstable.
Inspired by curriculum learning~\citep{bengio2009curriculum, kumar2010self}, we therefore organize training around feasibility in two phases: a warmup phase that gradually introduces the objective, and a subsequent phase that progressively tightens the feasibility requirement.

During the first $T_{\mathrm{wu}}$ warmup steps, we linearly ramp the objective and integrality terms into the loss, so that early training focuses on feasibility before the full trade-off is introduced, as follows:
\begin{equation}\label{eq:warmup-ramp}
\begin{aligned}
\mathcal{L}(\hat{\rvx}; \alpha, \mathfrak{c})
&= \,\mathrm{sg}[\omega]\,\left(\eta_{\mathrm{o}}
\mathcal{L}_{\mathrm{obj}}(\tilde{\rvx}; \mathfrak{c})
+ \eta_{\mathrm{i}}\lambda\,\mathcal{L}_{\mathrm{int}}(\hat{\rvx})\right)
+ (1-\omega),
\\
\mathcal{L}_{\mathrm{total}}
&= \frac{1}{2H}\sum_{h=1}^{H}
\Bigl[\mathcal{L}\bigl(\hat{\rvx}^{(h)}; \alpha_h, \rvc\bigr)
+ \mathcal{L}\bigl(\hat{\rvx}_{\mathrm{cmp}}^{(h)}; \alpha_h, \rvc_{\mathrm{cmp}}\bigr)\Bigr],
\end{aligned}
\end{equation}
where the warmup factors $\eta_{\mathrm{o}} = \min(1,\ 2t/T_{\mathrm{wu}})$ and $\eta_{\mathrm{i}} = \min(1,\ t/T_{\mathrm{wu}})$ ease in the objective and integrality terms over training step $t$; the objective leads so that early training is not locked into premature integer assignments.
$\mathcal{L}_{\mathrm{obj}}(\tilde{\rvx}; \mathfrak{c}) = \mathfrak{c}^\top\tilde{\rvx}/\|\mathfrak{c}\|_1$ evaluates the objective with coefficients $\mathfrak{c} \in \{\rvc, \rvc_{\mathrm{cmp}}\}$, and $\omega$ is the gate computed at the rounded prediction $\tilde{\rvx}$ with exponent $\alpha$.


Since $\gamma_{\mathrm{thr}}$ in \Cref{prop:exact-recovery} is instance-dependent, selecting a single suitable $\gamma$ is nontrivial: a large $\gamma$ makes early training hard, while a small $\gamma$ may fall below $\gamma_{\mathrm{thr}}$.
Our \emph{curriculum penalty scheduler} therefore begins with a small $\gamma$ and increases it as training progresses by monitoring $\mathcal{L}_{\mathrm{total}}$:
\begin{equation}\label{eq:curriculum}
\gamma \leftarrow
\begin{cases}
\rho\,\gamma, & \text{if } \mathcal{L}_{\mathrm{total}} < \mathcal{L}_{\mathrm{ref}},\\
\gamma, & \text{otherwise,}
\end{cases}
\qquad
\mathcal{L}_{\mathrm{ref}}
= \mathcal{L}_{\mathrm{best}}
+ \epsilon_{\mathrm{a}}\, q^2,
\end{equation}
where $\rho > 1$ is a growth factor,
$\mathcal{L}_{\mathrm{best}}$ is the loss recorded at the most recent increase,
$q$ counts consecutive steps without improvement,
and $\epsilon_{\mathrm{a}} > 0$ keeps the schedule from freezing.
Upon each increase, $\mathcal{L}_{\mathrm{best}}$ is re-evaluated with the current predictions at the new $\gamma$, and $q$ is reset; \Cref{apdx:curriculum} details the full procedure.
\Cref{cor:reach-threshold} formalizes that $\gamma$ surpasses the threshold $\gamma_{\mathrm{thr}}$ of \Cref{prop:exact-recovery} after sufficiently many active steps, at which point the guarantee applies. 

\setcounter{corollary}{1}
\begin{restatable}{corollary}{reachthreshold}\label{cor:reach-threshold}
Let $\gamma_{\mathrm{thr}}$ be as in \Cref{prop:exact-recovery} and $\gamma_0 > 0$ the initial penalty weight.
Suppose that predictions remain in $B$.
Then, the update rule of \cref{eq:curriculum} does not stall while the scheduler is active, and after $N = \max\!\big(0, \lceil \log_\rho(\gamma_{\mathrm{thr}}/\gamma_0) \rceil + 1\big)$ increases, $\gamma > \gamma_{\mathrm{thr}}$; $N$ is $0$ if $\gamma_{\mathrm{thr}} = 0$.

\end{restatable}



\vspace{-0.15cm}
\subsection{Inference-time trade-off control} \label{sec:inference-time-control}
\vspace{-0.1cm}

During training, the strictness factors $\{\tau_h\}_{h=1}^{H}$ are learned at $H$ levels.
At inference, sweeping $\tau \in [0,1]$ acts as a control knob to freely adjust the feasibility--objective trade-off.
We sample $H'$ strictness values spaced evenly over $[0,1]$.
The two decoders produce $2H'$ predictions $\hat{\rvx}^{(h')}$ and $\hat{\rvx}_{\mathrm{cmp}}^{(h')}$, which are rounded to integer candidates $\tilde{\rvx}^{(h')}$ and $\tilde{\rvx}_{\mathrm{cmp}}^{(h')}$, yielding a candidate pool $\mathcal{C}$ of size $2H'$.
LibrAx then returns the feasible candidate with the smallest $\rvc^\top\tilde{\rvx}$ over $\tilde{\rvx} \in \mathcal{C}$; if none is feasible, it instead returns the one minimizing the semi-hard loss averaged over the training exponents, $\tfrac{1}{H}\sum_{h=1}^{H} \mathcal{L}(\tilde{\rvx}; \alpha_h, \rvc)$ with $\eta=1$.

\section{Experiments} \label{sec:experiments}
\vspace{-0.2cm}

We address four core questions:
\textbf{(Q1)} How effective is LibrAx as a solution predictor in quality, feasibility, and speed?
\textbf{(Q2)} How well does it generalize to unseen, harder instances?
\textbf{(Q3)} How effectively does sweeping the strictness factor navigate the trade-off?
\textbf{(Q4)} How much do predictions accelerate an ILP solver?
Further setup details and analyses appear in \Cref{apdx:setup,apdx:additional-exp}.


\vspace{-0.1cm}
\subsection{Experimental setup} \label{sec:setup}
\vspace{-0.1cm}

\paragraph{Baselines.}

We compare against state-of-the-art \emph{ILP solution predictors} that report the feasibility of their predictions: DDIM~\citep{kdd_complete} and DiffILO~\citep{iclr_complete}.
We exclude \emph{partial}-solution predictors~\citep{nair2020solving, PAS, huang2024contrastive, liu2025apollo}: they fail to generate feasible solutions on their own across most instances~\citep{kdd_complete, iclr_complete, lee2026rlsph}, falling outside our setting.
We also include LP-R, which rounds the LP relaxation solution, a learning-free use of the premise in \Cref{sec:ilp}.
The commercial solver Gurobi and the open-source solver SCIP further serve as learning-free references: we compare against them via the time they take to match each method's solutions\,(TTM; defined below).
All learned baselines use their default settings, except for resource-driven adjustments\,(\Cref{apdx:training-cost}).
At inference, all learned methods predict 50 candidate solutions\,($H'=25$ for LibrAx).

\vspace{-0.2cm}
\paragraph{Benchmarks.}
In the main experiments, we evaluate on NP-hard ILP problems used in both learned baseline works\,\citep{kdd_complete, iclr_complete}:
maximum independent set\,(MIS)\,\citep{bergman2016decision},
combinatorial auctions\,(CA)\,\citep{leyton2000towards},
and set covering\,(SC)\,\citep{balas1980set}.
For each, we draw datasets from Distributional MIPLIB\,\citep{huang2024distributional}, which categorizes distributions by hardness tier.
We focus on its \emph{Very Hard}\,(VH) and \emph{Very Hard2}\,(VH2) tiers, where exact solvers may struggle to obtain high-quality solutions within a short time budget, making these tiers well suited to evaluating primal heuristics, which aim to obtain high-quality solutions quickly.
The VH tier contains distributions in which no instance is solved to optimality within one hour, while VH2 is the hardest tier for each domain.
Each dataset contains 1{,}000 instances: 800 for training, 100 for validation, and 100 for test.
For the VH2 datasets, we use only the test set.





\vspace{-0.2cm}
\paragraph{Metrics.}

Since both quality and speed are decisive, as discussed in \Cref{sec:intro}, we evaluate them across four angles:
quality via the \textit{primal gap}\,(PG)\,\citep{berthold2013measuring, huang2024contrastive} and the \textit{feasibility rate}\,(FR)\,\citep{kdd_complete, lee2026rlsph};
speed via the \textit{time to produce}\,(TTP);
both jointly via the \textit{time to match}\,(TTM).
PG measures the gap between the method's objective value $z$ and the reference $z^*$, where $z^*$ is the best value found by standalone Gurobi within 60 minutes: $\operatorname{PG}(z)=\frac{|z-z^*|}{\max(|z|,|z^*|,\epsilon)}$, which is set to 1 when no feasible solution is found\,\citep{berthold2013measuring} and reported as a percentage.
FR is the percentage of test instances for which a feasible solution is found.
TTP measures the time to produce solutions, from data loading through rounding.
TTM measures the time for a standalone solver to reach an objective value at least as good as the method's best solution, under a 1-hour time limit; unmatched runs are assigned the time limit, while runs with no feasible solution are assigned 0.
TTM indicates the relative solver effort required to attain the same solution quality, given that learned predictors use a single GPU with one CPU thread for inference, whereas the solvers run on CPU using a single thread (\Cref{apdx:setup}).
TTP and TTM are reported as wall-clock time in seconds.
Aggregate improvements report geometric means over datasets.





\begin{table}[b]
\centering
\caption{Solution prediction performance on the VH and VH2 tiers. Learned methods are trained on VH only. TTP and TTM are in seconds. TTM is per solver\,(G: Gurobi, S: SCIP). 
Best values per hardness tier and domain are in bold, and second-best are underlined; FR is not highlighted.}
\vspace{-0.2cm}
\label{tab:main-results}
\small
\renewcommand{\arraystretch}{0.9}
\setlength{\tabcolsep}{3.5pt}
\begin{tabular*}{\textwidth}{@{\extracolsep{\fill}}ccrrrrr|rrrrr}
\specialrule{1pt}{0pt}{2pt}
\multirow{2}{*}[-3pt]{Domain} & \multirow{2}{*}[-3pt]{Method} & \multicolumn{5}{c|}{Very Hard\,(VH)} & \multicolumn{5}{c}{Very Hard2\,(VH2)} \\
\cmidrule[0.5pt](l{0.2em}r{0.2em}){3-12} 
 &  & FR$\uparrow$ & PG$\downarrow$ & TTP$\downarrow$ & TTM$_{\mathrm{G}}$$\uparrow$ & TTM$_{\mathrm{S}}$$\uparrow$
                & FR$\uparrow$ & PG$\downarrow$ & TTP$\downarrow$ & TTM$_{\mathrm{G}}$$\uparrow$ & TTM$_{\mathrm{S}}$$\uparrow$ \\
\specialrule{1pt}{2pt}{2pt}   
\multirow{4}{*}{MIS}
& LP-R    & 100 & 99.3 & \underline{0.63}   & \underline{1.0}   & \underline{1.0}   & 100 & \underline{99.3}  & \underline{1.96}    & \underline{1.0}    & \underline{1.0}    \\
& DDIM    & 32  & \underline{74.9} & 411.80 & 0.3   & 0.3   & 0   & 100.0 & 1430.62 & 0.0    & 0.0    \\
& DiffILO & 0   & 100.0 & 0.78   & 0.0   & 0.0  & 0   & 100.0 & 2.21    & 0.0    & 0.0    \\
& LibrAx  & 100 & \textbf{6.5} & \textbf{0.12}   & \textbf{648.3} & \textbf{793.3}  & 100 & \textbf{5.9}   & \textbf{0.25}    & \textbf{2486.5} & \textbf{2841.8} \\
\cmidrule[0.5pt](l{0.1em}r{0.1em}){1-12} 
\multirow{4}{*}{CA}
 & LP-R    & 100 & 48.1 & 5.67   & 1.0   & \underline{1.0}   & 100 & 47.4  & 35.72   & \underline{1.0}    & \underline{1.0}    \\
 & DDIM    & 100 & \underline{27.0} & 94.48  & \underline{2.1}   & \underline{1.0}   & 100 & \underline{32.5}  & 392.05  & \underline{1.0}    & \underline{1.0}    \\
 & DiffILO & 0   & 100.0 & \underline{0.23}   & 0.0   & 0.0  & 0   & 100.0 & \underline{0.44}    & 0.0    & 0.0    \\
 & LibrAx  & 100 & \textbf{20.0} & \textbf{0.06}   & \textbf{4.8}   & \textbf{151.1} & 100 & \textbf{20.3}  & \textbf{0.10}    & \textbf{33.9}   & \textbf{317.4}  \\
\cmidrule[0.5pt](l{0.1em}r{0.1em}){1-12} 
\multirow{4}{*}{SC}
 & LP-R    & 0   & 100.0 & \underline{1.22}   & 0.0   & 0.0  & 0   & 100.0 & \textbf{2.06}    & 0.0    & 0.0    \\
 & DDIM    & 100 & \textbf{21.4} & 92.05  & \textbf{17.0}  & \textbf{6.3}   & 100 & 66.8  & 342.24  & \textbf{31.1}   & \underline{15.2}   \\
 & DiffILO & 95  & \underline{32.8} & 2.75   & 15.9  & \underline{6.0}   & 100 & \underline{62.6}  & 4.94    & \textbf{31.1}   & \textbf{15.3}   \\
 & LibrAx  & 100 & 45.7 & \textbf{1.18}   & \underline{16.5}  & \textbf{6.3}   & 100 & \textbf{57.1}  & \underline{2.52}    & \textbf{31.1}   & \textbf{15.3}  \\
\specialrule{1pt}{2pt}{0pt}
\end{tabular*}
\end{table}

\subsection{Solution prediction performance} \label{sec:exp1}
\vspace{-0.1cm}

\Cref{tab:main-results}\,(left) reports the results on the VH tier.
Averaged across domains, LibrAx attains a PG $4.3\times$, $1.9\times$, and $3.8\times$ lower than LP-R, DDIM, and DiffILO, respectively.
It also produces solutions within 1.2 seconds, $8.1\times$, $760.1\times$, and $3.9\times$ faster, respectively.
These gains come despite a lower total training cost, as DDIM and DiffILO require 46$\times$ and 11$\times$ LibrAx's cost, respectively\,(\Cref{apdx:training-cost}); DDIM's gap stems mostly from collecting labels with a solver, which unsupervised training avoids.
Under our hardware setup, Gurobi and SCIP need $185\times$ and $453\times$ the time LibrAx spends to reach the same solution quality.
Under short budgets, LibrAx outperforms Gurobi on all three domains and SCIP on all but CA; under matched time, it outperforms SCIP across all six settings\,(\Cref{apdx:short-budget}).
Within LibrAx's candidate pool, the loss-minimizing candidate is feasible on every instance\,(\Cref{apdx:alignment}).
On SC, although the learned baselines attain a better PG, their TTM is comparable to LibrAx's as the solver overtakes all three at nearly the same time.




DiffILO fails to produce a feasible solution on MIS and CA.
Its implementation caps the adaptive penalty weight, yet the cap can be insufficient to meet the threshold required by its guarantee---\textbf{the penalty-weight dilemma}.
On the failing domains, the weight indeed reaches its cap, while removing the cap on MIS to match DiffILO's published update rule lets the penalty dominate the loss; a sweep over intermediate caps confirms sensitivity to the penalty-weight cap, with the validation-selected cap achieving 100\% FR and a PG of 9.5 on the test set\,(\Cref{apdx:diffilo-mu}).
In contrast, a cross-benchmark evaluation shows that LibrAx transfers to the MIS and CA datasets used by DiffILO without changing its penalty-related hyperparameters\,(\Cref{apdx:cross-benchmark}).
Our semi-hard constrained loss bypasses this dilemma in two ways.
First, the gated penalty sharpens with $\gamma$ without inflating the loss scale, so $\gamma$ can grow freely, up to $2.4 \times 10^{8}$ on SC\,(\Cref{apdx:train-curve}).
Second, heads with $\alpha > 1$ have a vanishing gate slope near zero violation\,(\cref{eq:near-zero-slope}), so the penalty dominates their gradients less even at large $\gamma$.
DDIM incurs the longest TTP, up to 412 seconds on MIS, as its quality depends on many sequential sampling steps~\citep{kdd_complete}; LibrAx generates all 50 candidates in one forward pass.
Yet, DDIM yields a worse PG than LibrAx on MIS and CA, even on the subset of MIS instances where it predicts feasible solutions\,(21.7\% vs.\ 6.5\% for LibrAx).
The learned baselines thus fail to pursue the objective while maintaining feasibility, and LP-R shares LibrAx's premise but ignores the integrality requirement.
LibrAx closes both gaps by making the trade-off controllable\,(\Cref{sec:exp_ctrl}) and by learning to predict solutions that stay feasible after rounding.




\subsection{Generalization to harder instances} \label{sec:exp-gen}
\vspace{-0.1cm}

\Cref{tab:main-results}\,(right) reports the results on the VH2 tier, which no learned method has seen during training.
LibrAx attains the best PG on all domains while maintaining a 100\% FR.
DDIM loses feasibility entirely on MIS, and DiffILO still finds no feasible solution on MIS and CA, while its FR on SC rises from 95\% to 100\%.
The baselines' in-distribution advantage on SC does not transfer: the PG ranking flips in LibrAx's favor.
Under our hardware setup, the gap widens on VH2: Gurobi and SCIP need $347\times$ and $603\times$ LibrAx's time to match its solution quality, up from $185\times$ and $453\times$ on VH.
\Cref{sec:exp_ctrl} attributes this robustness to the spectrum.



\subsection{Controllability of the trade-off spectrum} \label{sec:exp_ctrl}
\vspace{-0.1cm}

\begin{figure}[h]
  \centering
  \includegraphics[width=1.0\textwidth]{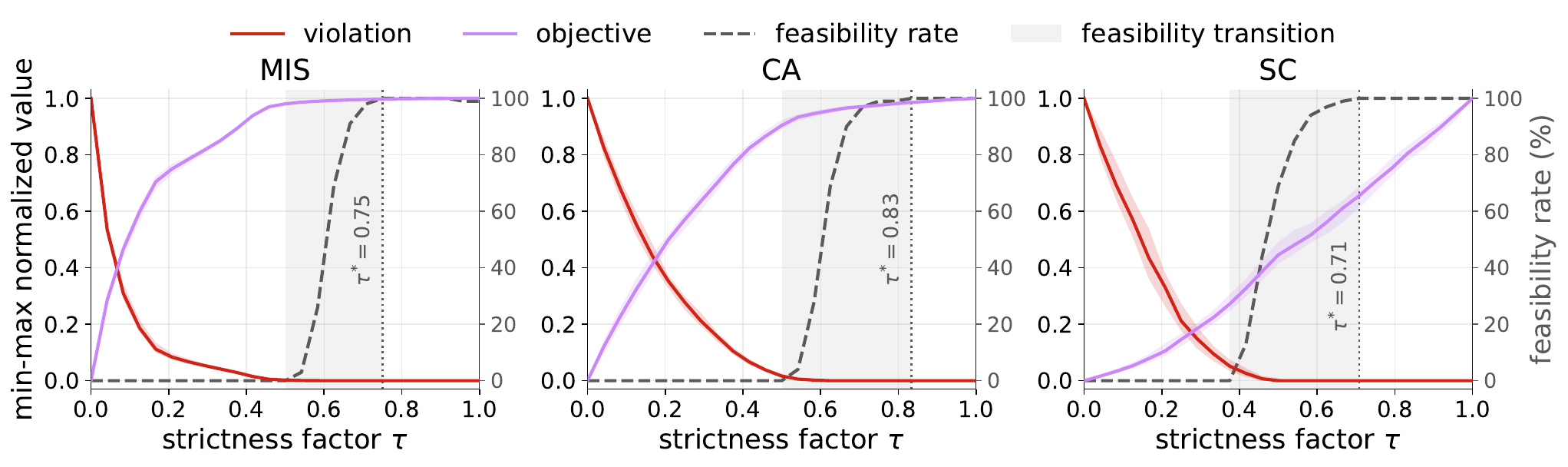}
  \vspace{-0.6cm}
\caption{Feasibility--objective spectrum swept by $\tau$ on the VH tier. Solid lines (with IQR bands) show min--max normalized values. 
Dashed lines\,(right axis) and shaded regions denote feasibility rate and transition zone ($0 \to 100\%$). 
Dotted lines mark $\tau^*$, the threshold achieving 100\% FR.}
\label{fig:spectrum}
\end{figure}

\Cref{fig:spectrum} shows the sweep over the strictness factor $\tau$.
As $\tau$ grows, the violation falls nearly monotonically to zero while the objective is sacrificed: the per-instance Spearman correlation between $\tau$ and the violation is below $-0.99$ on average where the violation is nonzero, and that between $\tau$ and the objective value exceeds $0.99$.
Once a prediction becomes feasible, a larger $\tau$ maintains feasibility for 100\% of such points on CA and SC, and 99.7\% on MIS.
The first feasible point\,(the knee) thus marks the loosest strictness that feasibility permits.
Its location varies across instances, forming the transition zone.
Notably, on CA, the threshold $\tau^{*} = 0.83$ for 100\% FR lies beyond the range of trained $\tau$\,($[0.16, 0.77]$), yet the sweep still attains full feasibility by extrapolation\,(\Cref{apdx:spectrum-instance}).


The knee, however, is unknown in advance.
Taking $\tau^{*}$ estimated on the validation set as a fixed operating point\,(Fix) underperforms sweeping\,(Swp) on all domains and tiers\,(\Cref{tab:fixed-tau}).
Fix also remains vulnerable to distribution shift despite conservative validation selection\,(FR drops to 99\% on MIS-VH2), similar to other single-point baselines\,(\Cref{tab:main-results}).
Even when matched to Swp in the number of sampled candidates, fixed-point variants still underperform Swp\,(\Cref{apdx:fix-vs-swp}).
As the required operating point varies by instance and difficulty, it should not be fixed at a single value.

\begin{table}[h]
\centering
\caption{A fixed operating point selected on the validation set\,(Fix) versus the sweep\,(Swp).}
\vspace{-0.2cm}
\label{tab:fixed-tau}
\small
\renewcommand{\arraystretch}{0.9}
\setlength{\tabcolsep}{7pt}
\begin{tabular}{c cccc cccc cccc}
\specialrule{1pt}{0pt}{2pt}
\multirow{3}{*}[-5pt]{Metric} & \multicolumn{4}{c}{MIS} & \multicolumn{4}{c}{CA} & \multicolumn{4}{c}{SC} \\
 \cmidrule[0.5pt](l{0.3em}r{0.4em}){2-5} 
 \cmidrule[0.5pt](l{0.3em}r{0.4em}){6-9} 
 \cmidrule[0.5pt](l{0.3em}r{0.4em}){10-13} 
 & \multicolumn{2}{c}{VH} & \multicolumn{2}{c}{VH2}
 & \multicolumn{2}{c}{VH} & \multicolumn{2}{c}{VH2}
 & \multicolumn{2}{c}{VH} & \multicolumn{2}{c}{VH2} \\
\cmidrule[0.5pt](l{0.3em}r{0.4em}){2-3} 
\cmidrule[0.5pt](l{0.3em}r{0.4em}){4-5} 
\cmidrule[0.5pt](l{0.3em}r{0.4em}){6-7} 
\cmidrule[0.5pt](l{0.3em}r{0.4em}){8-9} 
\cmidrule[0.5pt](l{0.3em}r{0.4em}){10-11} 
\cmidrule[0.5pt](l{0.3em}r{0.4em}){12-13} 
 & Fix & Swp & Fix & Swp & Fix & Swp
       & Fix & Swp & Fix & Swp & Fix & Swp \\
\specialrule{1pt}{2pt}{2pt}   
FR\,$\uparrow$ & 100 & 100 & 99 & 100 & 100 & 100 & 100 & 100 & 100 & 100 & 100 & 100 \\
PG\,$\downarrow$ &  7.0 & 6.5 & 7.2 & 5.9 & 21.4 & 20.0 & 21.4 & 20.3 & 60.5 & 45.7 & 75.1 & 57.1 \\
\specialrule{1pt}{2pt}{0pt}
\end{tabular}
\end{table}

\vspace{-0.1cm}
\subsection{Solver acceleration} \label{sec:exp-acceler}
\vspace{-0.1cm}


We compare Gurobi with and without LibrAx's prediction on the VH2 tier under a one-hour budget; LibrAx's predictions consistently outperform the baselines' as trust-region centers under a short budget\,(\Cref{apdx:exp-center}).
Predictions are supplied either as an initial incumbent alone\,(Start) or additionally with a trust region\,(Start+TR) following~\citet{iclr_complete}.
We evaluate performance using the primal integral\,(PI)~\citep{berthold2013measuring}, calculated as the sum over the one-hour budget of the incumbent's gap to the per-instance best objective value across all runs.
All timings for warm-started runs include LibrAx's TTP.
Details of the trust region and PI computation appear in \Cref{apdx:setup}.

\begin{figure}[h]
    \vspace{-0.1cm}
  \centering
  \includegraphics[width=1.0\textwidth]{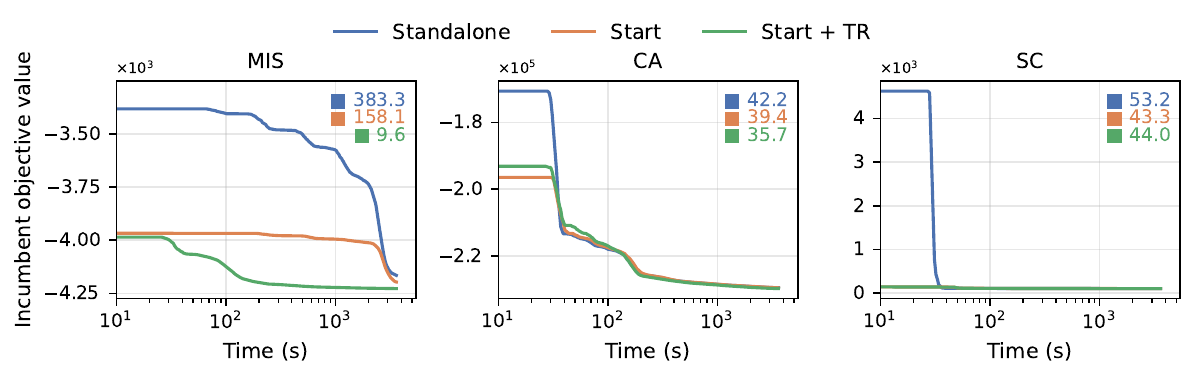}
  \vspace{-0.7cm}
\caption{Incumbent objective value over time on the VH2 tier for standalone Gurobi\,(Standalone) and the warm-started variants\,(Start and Start+TR). Each panel reports the PI of each method.}
\vspace{-0.1cm}
\label{fig:anytime}
\end{figure}

\Cref{fig:anytime} traces the incumbent objective over time, averaged over test instances, with the PI per domain.
Warm-starting gives an immediate advantage over standalone Gurobi in all domains, improving PI by $1.5\times$\,(Start) and $3.8\times$\,(Start+TR) on average.
On MIS, where the solver struggles most\,(\Cref{tab:main-results}), the prediction and the trust region act synergistically: on average, Start+TR reaches in 124 seconds the objective that standalone Gurobi attains only after 3{,}407 seconds.
On CA and SC, the gains are modest and concentrated in the early phase, and the trust region adds little on SC.




\subsection{Ablation study} \label{sec:ablation}
\vspace{-0.1cm}

\Cref{tab:ablation} reports ablation results on CA-VH and MIS-VH, comparing LibrAx against the following variants.
Ens-$\alpha$ independently trains $H$ single-head models with evenly spaced $\alpha \in [1,3]$ and a fixed strictness factor, selecting the best solution per instance.
Rand-$\tau$ samples $\tau_h$ uniformly from $[0,1)$ during training while keeping the default $\alpha_h$.
Grid-$\tau$ fixes $\tau_h$ to evenly spaced values over $[0,1]$ while keeping the default $\alpha_h$.
W/ Soft replaces our loss with a soft-constrained loss.
W/o PS disables the penalty scheduler.
W/o INT removes the integrality term ($\lambda=0$).
W/o AUX removes the auxiliary objective.
W/o AC replaces the AC layers\,(\cref{eq:ac-layer}) with the bipartite GNN of \citet{gasse2019exact}.
Except for the stated modification, each variant is identical to the default LibrAx.

\begin{table}[h]
\centering
\caption{Ablation results on CA and MIS in the VH tier.
$^*$ indicates a statistically significant difference from LibrAx across test instances under a Wilcoxon signed-rank test ($p<0.05$).}
\vspace{-0.2cm}
\label{tab:ablation}
\small
\renewcommand{\arraystretch}{0.9}
\setlength{\tabcolsep}{4pt}
\begin{tabular}{ccccccccccc}
\specialrule{1pt}{0pt}{2pt}
Domain & Metric & LibrAx &  Ens-$\alpha$ & Rand-$\tau$ & Grid-$\tau$ & W/ Soft  & W/o PS & W/o INT &   W/o AUX &  W/o AC \\
\specialrule{1pt}{2pt}{2pt}   
\multirow{2}{*}{CA} & FR\,$\uparrow$ & 100 & 100 & 99 & 100 & 100  & 95 & 100 & 100 & 100 \\
 & PG\,$\downarrow$ & 20.0 & 31.3$^*$ & 28.3$^*$ & 21.8$^*$ & 22.8$^*$  & 37.4$^*$ & 100.0$^*$ & 20.3 & 20.2 \\
\cmidrule[0.5pt](l{0.3em}r{0.4em}){1-11} 
\multirow{2}{*}{MIS} & FR\,$\uparrow$ & 100 & 100 & 90 & 100 & 100 & 0 & 94 & 100 & 100 \\
 & PG\,$\downarrow$ & 6.5 & 7.4$^*$ & 16.6$^*$ & 6.5 & 6.9$^*$ & 100.0$^*$ & 15.2$^*$ & 6.6 & 6.8$^*$ \\
\specialrule{1pt}{2pt}{0pt}
\end{tabular}
\end{table}

Ens-$\alpha$ degrades PG on both domains; see \Cref{apdx:ind-alpha} for individual-head results and a candidate-count-matched comparison.
LibrAx's joint multi-head training is also more computationally efficient, avoiding the $H$ separate training runs and separate model evaluations at inference required by Ens-$\alpha$.
Rand-$\tau$ also worsens performance, indicating the importance of aligning the conditioning with heterogeneous loss heads.
Grid-$\tau$ yields a higher PG on CA but does not differ significantly from LibrAx on MIS, indicating that learning the strictness factors has a modest effect on solution quality.
W/ Soft increases PG on both domains and remains prone to the penalty-weight dilemma\,(\Cref{apdx:w_soft}).
W/o PS fails to maintain full feasibility, underscoring the value of gradually tightening the feasibility requirement.
W/o INT leads to 100\% PG on CA and reduces feasibility and solution quality on MIS.
The final two variants\,(W/o AUX and W/o AC) exhibit slower convergence\,(\Cref{apdx:convergence});
in terms of PG, W/o AUX does not differ significantly from LibrAx, while W/o AC does not differ significantly from LibrAx on CA but yields a modest degradation on MIS.


\section{Related work}\label{sec:related}

\paragraph{Solution prediction for ILP.}

Most ILP solution predictors are supervised, imitating near-optimal targets that require costly solver runs to collect~\citep{nair2020solving, PAS, huang2024contrastive, liu2025apollo}.
Unsupervised training is more recent for ILP: losses that penalize constraint violation were first studied for specific CO problems~\citep{karalias2020erdos, gaile2022unsupervised, schuetz2022combinatorial, wang2023unsupervised} and later extended to ILP by \citet{iclr_complete}.
These losses are soft-constrained and thus subject to the penalty-weight dilemma.
Our semi-hard constrained loss instead bypasses the dilemma with a bounded penalty scale and a vanishing gate slope for $\alpha>1$.
\Cref{apdx:related} provides a broader overview of ML for ILP.

\vspace{-0.25cm}

\paragraph{Controllable trade-offs.}
In multi-objective learning, preference vectors steer models across the Pareto front, realizing a chosen trade-off on demand~\citep{lin2019pareto, navon2021learning, ruchte2021scalable}.
P-MOCO brings this idea to a specific class of multi-objective CO problems~\citep{lin2022pareto}, but feasibility is not part of what is learned---it is preserved by construction, so violation never enters the trade-off.
For ILP solution predictors, by contrast, maintaining feasibility while optimizing the objective remains the central challenge.
Extending this equal-footing scalarization directly to ILP---treating the violation as one more goal---yields a soft-constrained loss, which is prone to the penalty-weight dilemma.
Diffusion-based predictors such as DDIM also admit inference-time adjustment via a manually tuned guidance weight~\citep{kdd_complete}; yet each operating point requires a separate guided run of multiple inference steps.
In contrast, LibrAx learns this control and generates the spectrum in a single forward pass.
To the best of our knowledge, LibrAx is the first ILP solution predictor to learn control over the feasibility--objective trade-off.

\vspace{-0.25cm}

\paragraph{GNN for ILP solution prediction.}
Most learned predictors for ILP follow the standard bipartite GNN~\citep{gasse2019exact}, encoding an instance as a variable--constraint bipartite graph and alternating variable-to-constraint and constraint-to-variable message passing~\citep{nair2020solving, yoon2022confidence, PAS, huang2024contrastive, kdd_complete, liu2025apollo, iclr_complete}.
This design is theoretically supported: GNNs on this encoding can approximate ILP solution mappings under suitable conditions~\citep{chen2023milp}.
In practice, however, this approximation can be parameter-hungry; even on small instances\,($m = 6$, $n = 20$), a GNN trained to fit the optimal solution requires orders of magnitude more parameters than one trained to fit only the optimal objective value~\citep{chen2023milp}, and the architecture remains open to further improvement~\citep{iclr_complete}.
A well-established approach is to match architectural inductive biases to task structure, which aids generalization and data efficiency~\citep{battaglia2018relational}.
The AC layer follows this principle for ILP: its message passing can approximate the active-constraint recovery operator\,(\Cref{prop:exact-realization}), so the network need not learn that structure from scratch.



\section{Conclusion}

Existing solution predictors for ILP often fail to pursue the objective while maintaining feasibility.
We introduced LibrAx, an unsupervised solution predictor that closes this gap.
Since the feasibility--objective trade-off varies across instances, LibrAx does not fix it but generates the spectrum in a single forward pass, controlled via strictness factors.
Its semi-hard constrained loss bypasses the penalty-weight dilemma: the weight can grow without inflating the penalty scale, and the strictness toward feasibility is adjustable independently of the weight.
Furthermore, its AC layers accelerate training convergence.
On the Very Hard tiers of Distributional MIPLIB, LibrAx achieves lower primal gaps than existing solution predictors on five of six datasets and predicts faster on all six; the solver-effort gap further widens on the unseen, harder tier.
Sweeping the spectrum absorbs shifts in the trade-off without retraining or manual tuning.
Together with 100\% feasibility across all six main datasets, these results indicate that LibrAx balances objective quality and feasibility.
Warm-starting with LibrAx reduces PI on all tested domains, with the largest gains where the solver struggles most.
Preliminary results on a real-world domain suggest that LibrAx applies to general integer variables\,(\Cref{apdx:exp-integer}), and improving its performance in this setting is left for future work.





\newpage

\bibliography{iclr2027_conference}

@article{wang2023unsupervised,
  title={Unsupervised learning for combinatorial optimization needs meta-learning},
  author={Wang, Haoyu and Li, Pan},
  journal={arXiv preprint arXiv:2301.03116},
  year={2023}
}

@article{greening2023lead,
  title={Lead-time-constrained middle-mile consolidation network design with fixed origins and destinations},
  author={Greening, Lacy M and Dahan, Mathieu and Erera, Alan L},
  journal={Transportation Research Part B: Methodological},
  volume={174},
  pages={102782},
  year={2023},
  publisher={Elsevier}
}

@inproceedings{kdd_complete,
  title={Effective generation of feasible solutions for integer programming via guided diffusion},
  author={Zeng, Hao and Wang, Jiaqi and Das, Avirup and He, Junying and Han, Kunpeng and Hu, Haoyuan and Sun, Mingfei},
  booktitle={Proceedings of the 30th ACM SIGKDD Conference on Knowledge Discovery and Data Mining},
  pages={4107--4118},
  year={2024}
}

@inproceedings{iclr_complete,
  title={Differentiable integer linear programming},
  author={Geng, Zijie and Wang, Jie and Li, Xijun and Zhu, Fangzhou and Hao, Jianye and Li, Bin and Wu, Feng},
  booktitle={The Thirteenth International Conference on Learning Representations},
  year={2025}
}

@article{berthold2006primal,
  title={Primal heuristics for mixed integer programs},
  author={Berthold, Timo},
  year={2006},
  journal={Diploma thesis, Technische Universität Berlin}
}

@article{deb2000efficient,
  title={An efficient constraint handling method for genetic algorithms},
  author={Deb, Kalyanmoy},
  journal={Computer methods in applied mechanics and engineering},
  volume={186},
  number={2-4},
  pages={311--338},
  year={2000},
  publisher={Elsevier}
}

@article{chen2023end,
  author={Chen, Wenbo and Tanneau, Mathieu and Van Hentenryck, Pascal},
  journal={IEEE Transactions on Power Systems}, 
  title={End-to-End Feasible Optimization Proxies for Large-Scale Economic Dispatch}, 
  year={2024},
  volume={39},
  number={2},
  pages={4723-4734},
  doi={10.1109/TPWRS.2023.3317352}
}

@article{vaswani2017attention,
  title={Attention is all you need},
  author={Vaswani, Ashish and Shazeer, Noam and Parmar, Niki and Uszkoreit, Jakob and Jones, Llion and Gomez, Aidan N and Kaiser, {\L}ukasz and Polosukhin, Illia},
  journal={Advances in neural information processing systems},
  volume={30},
  year={2017}
}

@inproceedings{GAT,
title={Graph Attention Networks},
author={Petar Veličković and Guillem Cucurull and Arantxa Casanova and Adriana Romero and Pietro Liò and Yoshua Bengio},
booktitle={International Conference on Learning Representations},
year={2018},
url={https://openreview.net/forum?id=rJXMpikCZ},
}

@inproceedings{MPNN,
author = {Gilmer, Justin and Schoenholz, Samuel S. and Riley, Patrick F. and Vinyals, Oriol and Dahl, George E.},
title = {Neural Message Passing for Quantum Chemistry},
year = {2017},
publisher = {JMLR.org},
booktitle = {Proceedings of the 34th International Conference on Machine Learning - Volume 70},
pages = {1263–1272},
numpages = {10},
location = {Sydney, NSW, Australia},
series = {ICML'17}
}

@article{nair2020solving,
  title={Solving mixed integer programs using neural networks},
  author={Nair, Vinod and Bartunov, Sergey and Gimeno, Felix and Von Glehn, Ingrid and Lichocki, Pawel and Lobov, Ivan and O'Donoghue, Brendan and Sonnerat, Nicolas and Tjandraatmadja, Christian and Wang, Pengming and others},
  journal={arXiv preprint arXiv:2012.13349},
  year={2020}
}

@article{yoon2022confidence,
  title={Confidence threshold neural diving},
  author={Yoon, Taehyun},
  journal={NeurIPS 2021 ML4CO competition track},
  year={2022}
}

@inproceedings{PAS,
  title={A GNN-Guided Predict-and-Search Framework for Mixed-Integer Linear Programming},
  author={Han, Qingyu and Yang, Linxin and Chen, Qian and Zhou, Xiang and Zhang, Dong and Wang, Akang and Sun, Ruoyu and Luo, Xiaodong},
  booktitle={The Eleventh International Conference on Learning Representations},
  year={2023}
}

@book{floudas1995nonlinear,
  title={Nonlinear and mixed-integer optimization: fundamentals and applications},
  author={Floudas, Christodoulos A},
  year={1995},
  publisher={Oxford University Press}
}

@article{canturk2024scalable,
  title={Scalable Primal Heuristics Using Graph Neural Networks for Combinatorial Optimization},
  author={Cant{\"u}rk, Furkan and Varol, Taha and Aydo{\u{g}}an, Reyhan and {\"O}zener, Okan {\"O}rsan},
  journal={Journal of Artificial Intelligence Research},
  volume={80},
  pages={327--376},
  year={2024}
}

@inproceedings{leyton2000towards,
  title={Towards a universal test suite for combinatorial auction algorithms},
  author={Leyton-Brown, Kevin and Pearson, Mark and Shoham, Yoav},
  booktitle={Proceedings of the 2nd ACM conference on Electronic commerce},
  pages={66--76},
  year={2000}
}

@article{balas1980set,
  title={Set covering algorithms using cutting planes, heuristics, and subgradient optimization: a computational study},
  author={Balas, Egon and Ho, Andrew},
  journal={Combinatorial optimization},
  pages={37--60},
  year={1980},
  publisher={Springer}
}

@article{gasse2019exact,
  title={Exact combinatorial optimization with graph convolutional neural networks},
  author={Gasse, Maxime and Ch{\'e}telat, Didier and Ferroni, Nicola and Charlin, Laurent and Lodi, Andrea},
  journal={Advances in neural information processing systems},
  volume={32},
  year={2019}
}

@inproceedings{mapdp,
  title={Mapdp: Cooperative multi-agent reinforcement learning to solve pickup and delivery problems},
  author={Zong, Zefang and Zheng, Meng and Li, Yong and Jin, Depeng},
  booktitle={Proceedings of the AAAI conference on artificial intelligence},
  volume={36},
  pages={9980--9988},
  year={2022}
}

@article{mazyavkina2021reinforcement,
  title={Reinforcement learning for combinatorial optimization: A survey},
  author={Mazyavkina, Nina and Sviridov, Sergey and Ivanov, Sergei and Burnaev, Evgeny},
  journal={Computers \& Operations Research},
  volume={134},
  pages={105400},
  year={2021},
  publisher={Elsevier}
}

@inproceedings{
    liu2025apollo,
    title={Apollo-{MILP}: An Alternating Prediction-Correction Neural Solving Framework for Mixed-Integer Linear Programming},
    author={Haoyang Liu and Jie Wang and Zijie Geng and Xijun Li and Yuxuan Zong and Fangzhou Zhu and Jianye HAO and Feng Wu},
    booktitle={The Thirteenth International Conference on Learning Representations},
    year={2025}
}

@article{mirhoseini2021graph,
  title={A graph placement methodology for fast chip design},
  author={Mirhoseini, Azalia and Goldie, Anna and Yazgan, Mustafa and Jiang, Joe Wenjie and Songhori, Ebrahim and Wang, Shen and Lee, Young-Joon and Johnson, Eric and Pathak, Omkar and Nova, Azade and others},
  journal={Nature},
  volume={594},
  number={7862},
  pages={207--212},
  year={2021},
  publisher={Nature Publishing Group UK London}
}

@article{huang2024distributional,
  title={Distributional MIPLIB: a multi-domain library for advancing ml-guided milp methods},
  author={Huang, Weimin and Huang, Taoan and Ferber, Aaron M and Dilkina, Bistra},
  journal={arXiv preprint arXiv:2406.06954},
  year={2024}
}

@book{bergman2016decision,
  title={Decision diagrams for optimization},
  author={Bergman, David and Cire, Andre A and Van Hoeve, Willem-Jan and Hooker, John},
  volume={1},
  year={2016},
  publisher={Springer}
}

@inproceedings{gaile2022unsupervised,
  title={Unsupervised training for neural tsp solver},
  author={Gaile, El{\=\i}za and Draguns, Andis and Ozoli{\c{n}}{\v{s}}, Em{\=\i}ls and Freivalds, K{\=a}rlis},
  booktitle={International Conference on Learning and Intelligent Optimization},
  pages={334--346},
  year={2022},
  organization={Springer}
}

@article{van2017neural,
  title={Neural discrete representation learning},
  author       = {A{\"{a}}ron van den Oord and
                  Oriol Vinyals and
                  Koray Kavukcuoglu},
  journal={Advances in neural information processing systems},
  volume={30},
  year={2017}
}

@article{hubara2016binarized,
  title={Binarized neural networks},
  author={Hubara, Itay and Courbariaux, Matthieu and Soudry, Daniel and El-Yaniv, Ran and Bengio, Yoshua},
  journal={Advances in neural information processing systems},
  volume={29},
  year={2016}
}

@article{bengio2013estimating,
  title={Estimating or propagating gradients through stochastic neurons for conditional computation},
  author={Bengio, Yoshua and L{\'e}onard, Nicholas and Courville, Aaron},
  journal={arXiv preprint arXiv:1308.3432},
  year={2013}
}

@article{schuetz2022combinatorial,
  title={Combinatorial optimization with physics-inspired graph neural networks},
  author={Schuetz, Martin JA and Brubaker, J Kyle and Katzgraber, Helmut G},
  journal={Nature Machine Intelligence},
  volume={4},
  number={4},
  pages={367--377},
  year={2022},
  publisher={Nature Publishing Group UK London}
}

@article{karalias2020erdos,
  title={Erdos goes neural: an unsupervised learning framework for combinatorial optimization on graphs},
  author={Karalias, Nikolaos and Loukas, Andreas},
  journal={Advances in Neural Information Processing Systems},
  volume={33},
  pages={6659--6672},
  year={2020}
}

@inproceedings{huang2024contrastive,
  title={Contrastive predict-and-search for mixed integer linear programs},
  author={Huang, Taoan and Ferber, Aaron M and Zharmagambetov, Arman and Tian, Yuandong and Dilkina, Bistra},
  booktitle={Forty-first International Conference on Machine Learning},
  year={2024}
}

@inproceedings{kotary2022fast,
  title={Fast approximations for job shop scheduling: A lagrangian dual deep learning method},
  author={Kotary, James and Fioretto, Ferdinando and Van Hentenryck, Pascal},
  booktitle={Proceedings of the AAAI conference on artificial intelligence},
  volume={36},
  pages={7239--7246},
  year={2022}
}

@inproceedings{
lee2026rlsph,
title={{RL}-{SPH}: Learning to Achieve Feasible Solutions for Integer Linear Programs},
author={Tae-Hoon Lee and Min-Soo Kim},
booktitle={Forty-third International Conference on Machine Learning},
year={2026}
}

@book{tomlin1975scaling,
  title={On scaling linear programming problems},
  author={Tomlin, John A},
  year={1975},
  publisher={Springer}
}

@article{sonnerat2021learning,
  title={Learning a large neighborhood search algorithm for mixed integer programs},
  author={Sonnerat, Nicolas and Wang, Pengming and Ktena, Ira and Bartunov, Sergey and Nair, Vinod},
  journal={arXiv preprint arXiv:2107.10201},
  year={2021}
}

@article{labassi2022learning,
  title={Learning to compare nodes in branch and bound with graph neural networks},
  author={Labassi, Abdel Ghani and Ch{\'e}telat, Didier and Lodi, Andrea},
  journal={Advances in neural information processing systems},
  volume={35},
  pages={32000--32010},
  year={2022}
}

@article{gupta2020hybrid,
  title={Hybrid models for learning to branch},
  author={Gupta, Prateek and Gasse, Maxime and Khalil, Elias and Mudigonda, Pawan and Lodi, Andrea and Bengio, Yoshua},
  journal={Advances in neural information processing systems},
  volume={33},
  pages={18087--18097},
  year={2020}
}

@article{alvarez2017machine,
  title={A machine learning-based approximation of strong branching},
  author={Alvarez, Alejandro Marcos and Louveaux, Quentin and Wehenkel, Louis},
  journal={INFORMS Journal on Computing},
  volume={29},
  number={1},
  pages={185--195},
  year={2017},
  publisher={INFORMS}
}

@inproceedings{khalil2016learning,
  title={Learning to branch in mixed integer programming},
  author={Khalil, Elias and Le Bodic, Pierre and Song, Le and Nemhauser, George and Dilkina, Bistra},
  booktitle={Proceedings of the AAAI conference on artificial intelligence},
  volume={30},
  year={2016}
}

@article{he2014learning,
  title={Learning to search in branch and bound algorithms},
  author={He, He and Daum{\'e}, Hal and Eisner, Jason},
  journal={Advances in neural information processing systems},
  volume={27},
  year={2014}
}

@inproceedings{paulus2022learning,
  title={Learning to cut by looking ahead: Cutting plane selection via imitation learning},
  author={Paulus, Max B and Zarpellon, Giulia and Krause, Andreas and Charlin, Laurent and Maddison, Chris},
  booktitle={International conference on machine learning},
  pages={17584--17600},
  year={2022},
  organization={PMLR}
}

@inproceedings{tang2020reinforcement,
  title={Reinforcement learning for integer programming: Learning to cut},
  author={Tang, Yunhao and Agrawal, Shipra and Faenza, Yuri},
  booktitle={International conference on machine learning},
  pages={9367--9376},
  year={2020},
  organization={PMLR}
}

@article{song2020general,
  title={A general large neighborhood search framework for solving integer linear programs},
  author={Song, Jialin and Yue, Yisong and Dilkina, Bistra and others},
  journal={Advances in Neural Information Processing Systems},
  volume={33},
  pages={20012--20023},
  year={2020}
}

@inproceedings{liu2024mixed,
  title={Mixed-integer linear optimization via learning-based two-layer large neighborhood search},
  author={Liu, Wenbo and Wang, Akang and Yang, Wenguo and Shi, Qingjiang},
  booktitle={International Conference on Learning and Intelligent Optimization},
  pages={215--236},
  year={2025},
  organization={Springer}
}

@article{berthold2013measuring,
  title={Measuring the impact of primal heuristics},
  author={Berthold, Timo},
  journal={Operations research letters},
  volume={41},
  number={6},
  pages={611--614},
  year={2013},
  publisher={Elsevier}
}

@article{wu2021learning,
  title={Learning large neighborhood search policy for integer programming},
  author={Wu, Yaoxin and Song, Wen and Cao, Zhiguang and Zhang, Jie},
  journal={Advances in Neural Information Processing Systems},
  volume={34},
  pages={30075--30087},
  year={2021}
}

@inproceedings{huang2023searching,
  title={Searching large neighborhoods for integer linear programs with contrastive learning},
  author={Huang, Taoan and Ferber, Aaron M and Tian, Yuandong and Dilkina, Bistra and Steiner, Benoit},
  booktitle={International conference on machine learning},
  pages={13869--13890},
  year={2023},
  organization={PMLR}
}

@inproceedings{sgdr,
  title={Sgdr: Stochastic gradient descent with warm restarts},
  author={Loshchilov, Ilya and Hutter, Frank},
  booktitle={The 5th International Conference on Learning Representations},
  year={2017}
}

@inproceedings{
lin2022pareto,
title={Pareto Set Learning for Neural Multi-Objective Combinatorial Optimization},
author={Xi Lin and Zhiyuan Yang and Qingfu Zhang},
booktitle={International Conference on Learning Representations},
year={2022}
}

@inproceedings{ruchte2021scalable,
  title={Scalable pareto front approximation for deep multi-objective learning},
  author={Ruchte, Michael and Grabocka, Josif},
  booktitle={2021 IEEE international conference on data mining (ICDM)},
  pages={1306--1311},
  year={2021},
  organization={IEEE}
}

@inproceedings{
    navon2021learning,
    title={Learning the Pareto Front with Hypernetworks},
    author={Aviv Navon and Aviv Shamsian and Gal Chechik and Ethan Fetaya},
    booktitle={International Conference on Learning Representations},
    year={2021},
    url={https://openreview.net/forum?id=NjF772F4ZZR}
}

@article{lin2019pareto,
  title={Pareto multi-task learning},
  author={Lin, Xi and Zhen, Hui-Ling and Li, Zhenhua and Zhang, Qing-Fu and Kwong, Sam},
  journal={Advances in neural information processing systems},
  volume={32},
  year={2019}
}

@article{battaglia2018relational,
  title={Relational inductive biases, deep learning, and graph networks},
  author={Battaglia, Peter W and Hamrick, Jessica B and Bapst, Victor and Sanchez-Gonzalez, Alvaro and Zambaldi, Vinicius and Malinowski, Mateusz and Tacchetti, Andrea and Raposo, David and Santoro, Adam and Faulkner, Ryan and others},
  journal={arXiv preprint arXiv:1806.01261},
  year={2018}
}

@inproceedings{
chen2023milp,
title={On Representing Mixed-Integer Linear Programs by Graph Neural Networks},
author={Ziang Chen and Jialin Liu and Xinshang Wang and Wotao Yin},
booktitle={The Eleventh International Conference on Learning Representations},
year={2023}
}

@inproceedings{kuang2024rethinking,
  title={Rethinking branching on exact combinatorial optimization solver: The first deep symbolic discovery framework},
  author={Kuang, Yufei and Wang, Jie and Liu, Haoyang and Zhu, Fangzhou and Li, Xijun and Zeng, Jia and Hao, Jianye and Li, Bin and Wu, Feng},
  booktitle={International Conference on Learning Representations},
  volume={2024},
  pages={50302--50322},
  year={2024}
}

@book{nemhauser1988integer,
  title={Integer and Combinatorial Optimization},
  author={Nemhauser, George L. and Wolsey, Laurence A.},
  year={1988},
  publisher={Wiley-Interscience},
  address={New York},
  series={Wiley Series in Discrete Mathematics and Optimization}
}

@inproceedings{ml4co_comp,
  title={The machine learning for combinatorial optimization competition (ml4co): Results and insights},
  author={Gasse, Maxime and Bowly, Simon and Cappart, Quentin and Charfreitag, Jonas and Charlin, Laurent and Ch{\'e}telat, Didier and Chmiela, Antonia and Dumouchelle, Justin and Gleixner, Ambros and Kazachkov, Aleksandr M and others},
  booktitle={NeurIPS 2021 competitions and demonstrations track},
  pages={220--231},
  year={2022},
  organization={PMLR}
}

@inproceedings{bengio2009curriculum,
  title={Curriculum learning},
  author={Bengio, Yoshua and Louradour, J{\'e}r{\^o}me and Collobert, Ronan and Weston, Jason},
  booktitle={Proceedings of the 26th annual international conference on machine learning},
  pages={41--48},
  year={2009}
}

@article{kumar2010self,
  title={Self-paced learning for latent variable models},
  author={Kumar, M and Packer, Benjamin and Koller, Daphne},
  journal={Advances in neural information processing systems},
  volume={23},
  year={2010}
}

@article{liu2019self,
  title={Self-supervised generalisation with meta auxiliary learning},
  author={Liu, Shikun and Davison, Andrew and Johns, Edward},
  journal={Advances in Neural Information Processing Systems},
  volume={32},
  year={2019}
}

@article{liebel2018auxiliary,
  title={Auxiliary tasks in multi-task learning},
  author={Liebel, Lukas and K{\"o}rner, Marco},
  journal={arXiv preprint arXiv:1805.06334},
  year={2018}
}

@book{bertsimas1997introduction,
  title={Introduction to linear optimization},
  author={Bertsimas, Dimitris and Tsitsiklis, John N},
  volume={6},
  year={1997},
  publisher={Athena Scientific Belmont, MA}
}
\bibliographystyle{iclr2027_conference}


\newpage
\appendix

\crefalias{section}{appendix}   
\crefalias{subsection}{appendix}   
\crefalias{subsubsection}{appendix}

\section{Proofs}\label{apdx:proofs}
\scalaridentity*

\begin{proof}
Let $k \in S_i$, so that $a_{ki} \neq 0$ and $\rva_k^\top \rvx = b_k$. Separating the $i$-th term,
\[
\rva_k^\top \rvx = a_{ki}\, x_i + \sum_{\substack{j=1 \\ j \neq i}}^{n} a_{kj}\, x_j = b_k
\quad\Longrightarrow\quad
a_{ki}\, x_i = b_k - \sum_{\substack{j=1 \\ j \neq i}}^{n} a_{kj}\, x_j,
\]
and dividing by $a_{ki} \neq 0$ gives
\begin{equation}\label{eq:Ek}
x_i \;=\; \frac{1}{a_{ki}}\Bigl( b_k - \sum_{\substack{j=1 \\ j \neq i}}^{n} a_{kj}\, x_j \Bigr).
\end{equation}
Let $\{s_{ki}\}$ be any weights satisfying \cref{eq:weights}. 
Since they are supported on $S_i$, we have $\sum_{k \in S_i} s_{ki} = \sum_{k=1}^{m} s_{ki} = 1$. 
Multiplying \cref{eq:Ek} by $s_{ki}$ and summing over $k \in S_i$,
\[
x_i
\;=\; \Bigl(\sum_{k \in S_i} s_{ki}\Bigr) x_i
\;=\; \sum_{k \in S_i} \frac{s_{ki}}{a_{ki}}\Bigl( b_k - \sum_{\substack{j=1 \\ j \neq i}}^{n} a_{kj}\, x_j \Bigr),
\]
which is exactly \cref{eq:identity}.

\end{proof}

\exactrealization*
\begin{proof}
Take $d=1$ and $\phi=\varphi=\psi=\mathrm{id}$.
Then \cref{eq:ac-layer} reduces to
\[
x_i' \;=\; x_i + \sum_{k \in S_i} \frac{s_{ki}}{a_{ki}}\Bigl( b_k - \sum_{j=1}^{n} a_{kj}\, x_j \Bigr).
\]
Splitting $\sum_{j=1}^{n} a_{kj} x_j = a_{ki} x_i + \sum_{\substack{j=1 \\ j \neq i}}^{n} a_{kj} x_j$
and using $\sum_{k \in S_i} s_{ki} = 1$,
\[
x_i'
\;=\; x_i + \sum_{k \in S_i} \frac{s_{ki}}{a_{ki}}\Bigl( b_k - \sum_{\substack{j=1 \\ j \neq i}}^{n} a_{kj} x_j \Bigr)
- \Bigl( \sum_{k \in S_i} s_{ki} \Bigr) x_i
\;=\; \sum_{k \in S_i} \frac{s_{ki}}{a_{ki}}\Bigl( b_k - \sum_{\substack{j=1 \\ j \neq i}}^{n} a_{kj} x_j \Bigr),
\]
which is exactly the right-hand side of \cref{eq:identity}. 
\end{proof}

\exactrecovery*

\begin{proof}

Fix an offset $\beta \ge \max_{z \in B} \mathcal{L}_{\mathrm{obj}}(z)$ and let $g(\tilde{\rvx}) = \beta - \mathcal{L}_{\mathrm{obj}}(\tilde{\rvx}) \ge 0$, $g^\star = g(\rvx^\star)$, and $M = \max_{z\in B} g(z)$.
Since $\mathbb{Z}^n \cap B$ is finite and an infeasible integer point violates some linear constraint, the minimum violation $\delta = \min_{\tilde{\rvx} \in (\mathbb{Z}^n \cap B) \setminus \mathcal{F}} \mathcal{L}_{\mathrm{viol}}(\tilde{\rvx})$ is positive whenever an infeasible integer point exists; set $u_0 = \delta/(\delta+1)$.
We prove the claim with the explicit threshold $\gamma_{\mathrm{thr}} = (M - g^\star)/\bigl((1+g^\star)\,u_0^\alpha\bigr)$.

Within the set of predictions sharing the same rounded value, $\{\hat{\rvx} : \mathrm{round}(\hat{\rvx}) = \tilde{\rvx}\}$, 
the terms evaluated at the rounded prediction\,(i.e., $\mathcal{L}_{\mathrm{obj}}$ and $\omega$) are unchanged, while $\lambda\mathcal{L}_{\mathrm{int}} \ge 0$ vanishes at $\hat{\rvx} = \tilde{\rvx}$.
Hence $\mathcal{L}^\beta(\mathrm{round}(\hat{\rvx})) \le \mathcal{L}^\beta(\hat{\rvx})$ for every $\hat{\rvx} \in B$, so every minimizer of $\mathcal{L}^\beta$ over $B$ rounds to a minimizer over $\mathbb{Z}^n \cap B$; the analysis thus reduces to minimizing $\mathcal{L}^\beta$ over $\tilde{\rvx} \in \mathbb{Z}^n \cap B$.
Since detaching the gradient does not change the value and $\mathcal{L}_{\mathrm{int}}$ vanishes on integer points, on $\mathbb{Z}^n \cap B$ we use the value form $\mathcal{L}^\beta = \omega(\mathcal{L}_{\mathrm{obj}} - \beta) + (1-\omega) = 1 - \omega(1 + g)$, with $\omega = 1/(1+\gamma u^{\alpha})$.


\textbf{Feasible points.}
If $\tilde{\rvx}$ is feasible then $\mathcal{L}_{\mathrm{viol}} = 0$ by \cref{eq:viol-loss}, so $u = 0$ and $\omega = 1$.
Substituting $\omega = 1$ into the value form gives $\mathcal{L}^\beta(\tilde{\rvx}) = 1 - (1 + g) = -g(\tilde{\rvx})$.
Thus minimizing $\mathcal{L}^\beta$ over feasible points maximizes $g$.
Since $g = \beta - \rvc^\top \tilde{\rvx}/\|\rvc\|_1$ with $\beta$ and $\|\rvc\|_1$ constant, this is equivalent to minimizing $\rvc^\top \tilde{\rvx}$, i.e., solving the original ILP.
Its minimum is attained at $\rvx^\star$ with loss value $\mathcal{L}^\star = -g^\star$.

\textbf{Infeasible points.}
If $(\mathbb{Z}^n \cap B) \setminus \mathcal{F} = \emptyset$, every candidate point is feasible and the claim follows directly from the feasible-point analysis above; we therefore assume that an infeasible integer point exists, so that $\delta$ is defined.
By definition of $\delta$, every infeasible $\tilde{\rvx} \in \mathbb{Z}^n \cap B$ has $\mathcal{L}_{\mathrm{viol}}(\tilde{\rvx}) \ge \delta$, so $u \ge u_0$, and $\omega \le \omega_0 = 1/(1+\gamma u_0^{\alpha})$.
Since $g \le M$ on $B$, the value form gives
\[
\mathcal{L}^\beta(\tilde{\rvx}) = 1 - \omega(1 + g) \;\ge\; 1 - \omega_0(1 + M).
\]
It remains to show $1 - \omega_0(1+M) > \mathcal{L}^\star = -g^\star$, i.e., $\omega_0(1+M) < 1 + g^\star$.
Substituting $\omega_0$ and clearing the positive denominator, this is equivalent to
\[
1 + M < (1 + g^\star)(1 + \gamma u_0^{\alpha})
\;\Longleftrightarrow\;
\gamma > \frac{M - g^\star}{(1 + g^\star)\,u_0^{\alpha}} = \gamma_{\mathrm{thr}},
\]
which holds by assumption.
Hence $\mathcal{L}^\beta(\tilde{\rvx}) > -g^\star = \mathcal{L}^\star$ for every infeasible $\tilde{\rvx}$.

Combining the two cases, any minimizer of $\mathcal{L}^\beta$ over $\tilde{\rvx} \in \mathbb{Z}^n \cap B$ is feasible, and among feasible points minimizing $\mathcal{L}^\beta$ is equivalent to minimizing $\rvc^\top \tilde{\rvx}$; hence every such minimizer attains the optimal objective.
By the reduction at the beginning of the proof, every minimizer of $\mathcal{L}^\beta$ over $\hat{\rvx} \in B$ rounds to a feasible solution attaining the optimal objective.

\end{proof}

\setcounter{corollary}{0}
\begin{corollary}\label{cor:beta0}
Under the setting of \Cref{prop:exact-recovery}, suppose additionally that
$\mathcal{L}_{\mathrm{obj}}(\rvx^\star) < 1$.
Then there exists a finite threshold $\gamma_{\mathrm{thr}}^{(0)}$ such that,
for $\gamma > \gamma_{\mathrm{thr}}^{(0)}$, every minimizer of the unshifted
loss $\mathcal{L}$ in \cref{eq:semi-hard-loss} over $\hat{\rvx} \in B$
rounds to a feasible solution attaining the optimal objective.
\end{corollary}

\begin{proof}

For the unshifted case, use the same notation as in the proof of
\Cref{prop:exact-recovery} with
$g(\tilde{\rvx})=-\mathcal{L}_{\mathrm{obj}}(\tilde{\rvx})$.
Since $\mathcal{L}_{\mathrm{obj}}(\rvx^\star)<1$,
\[
1+g^\star=1-\mathcal{L}_{\mathrm{obj}}(\rvx^\star)>0.
\]

If no infeasible integer point exists, the claim follows directly from the
same rounding reduction and feasible-point analysis as in
\Cref{prop:exact-recovery}. We therefore assume that an infeasible integer
point exists, so that $u_0>0$ is defined as therein. We prove the claim with
the explicit finite threshold
\[
\gamma_{\mathrm{thr}}^{(0)}
=
\frac{M-g^\star}{(1+g^\star)\,u_0^\alpha}.
\]

As in the proof of \Cref{prop:exact-recovery}, the analysis reduces to
$\tilde{\rvx}\in\mathbb{Z}^n\cap B$, where
\[
\mathcal{L}
=
\omega\mathcal{L}_{\mathrm{obj}}+(1-\omega)
=
1-\omega(1+g),
\qquad
\omega=\frac{1}{1+\gamma u^\alpha}.
\]

\textbf{Feasible points.}
For feasible $\tilde{\rvx}$, $\omega=1$, so
$\mathcal{L}(\tilde{\rvx})
=\mathcal{L}_{\mathrm{obj}}(\tilde{\rvx})
=-g(\tilde{\rvx})$.
Since $g=-\rvc^\top\tilde{\rvx}/\|\rvc\|_1$ with
$\|\rvc\|_1$ constant, this is equivalent to minimizing
$\rvc^\top\tilde{\rvx}$.
Its minimum is attained at $\rvx^\star$ with loss value
$\mathcal{L}^\star=-g^\star$.

\textbf{Infeasible points.}
As in the proof of \Cref{prop:exact-recovery},
$\omega\le\omega_0=1/(1+\gamma u_0^\alpha)$ for every infeasible
$\tilde{\rvx}\in\mathbb{Z}^n\cap B$.
If $1+g(\tilde{\rvx})<0$, then
\[
\mathcal{L}(\tilde{\rvx})
=
1-\omega(1+g)
>
1
>
-g^\star
=
\mathcal{L}^\star,
\]
where the second inequality follows from $1+g^\star>0$.
For the remaining case where $1+g(\tilde{\rvx})\ge0$, since
$g\le M$ on $B$ and $\omega\le\omega_0$,
\[
\mathcal{L}(\tilde{\rvx})
=
1-\omega(1+g)
\ge
1-\omega_0(1+M).
\]
By the definition of $\gamma_{\mathrm{thr}}^{(0)}$ and $\omega_0$,
$\gamma>\gamma_{\mathrm{thr}}^{(0)}$ implies
$\omega_0(1+M)<1+g^\star$, and hence
\[
1-\omega_0(1+M)>-g^\star=\mathcal{L}^\star.
\]

Therefore, no infeasible integer point minimizes $\mathcal{L}$.
Together with the feasible-point analysis and the same rounding reduction
as in \Cref{prop:exact-recovery}, every minimizer of $\mathcal{L}$ over $B$
rounds to a feasible solution attaining the optimal objective.

\end{proof}

\begin{remark}\label{rem:integer-domain}
\Cref{prop:exact-recovery} should be read as certifying that the loss defines a well-posed target: over all predictions in $B$, every minimizer of the offset loss rounds to an ILP optimum.
In practice, the restriction $\hat{\rvx} \in B$ holds via sigmoid or clipping.
General finite bounds can be tightened to $\lceil \rvl \rceil$ and $\lfloor \rvu \rfloor$ without changing $\mathcal{F}$; the resulting integral bounds ensure $\mathrm{round}(\hat{\rvx}) \in B$ whenever $\hat{\rvx} \in B$.
The condition of \Cref{cor:beta0} is also satisfied across the benchmarks within its scope.
For MIS and CA, $\mathcal{L}_{\mathrm{obj}}\le 0$ under our minimization form.
For SC, the objective loss of feasible solutions produced by LibrAx is at most $0.004$ on VH and $0.011$ on VH2; hence $\mathcal{L}_{\mathrm{obj}}(\rvx^\star)<1$ for every test instance.
\end{remark}

\vspace{0.1cm}

\begin{remark}\label{rem:offset}
For the offset loss in \Cref{prop:exact-recovery}, any fixed $\gamma$, the offset $\beta$ leaves the surrogate backward field with respect to the prediction unchanged because $\operatorname{sg}[\omega]$ is detached and $\beta$ is constant.
This observation concerns only the backward updates and does not imply equivalence of forward minimizers; exactness of the unshifted training loss is established by \Cref{cor:beta0}.
\end{remark}


\vspace{0.2cm}

\reachthreshold*
\begin{proof}
Since predictions remain in $B$, $\mathcal{L}_{\mathrm{obj}}$ is
bounded.
In addition, the penalty $1-\omega$ is at most one.
Thus, $\mathcal{L}_{\mathrm{total}}$ is bounded above by some $C < \infty$.

We first show that $\gamma$ does not stall while the scheduler is active.
Suppose for contradiction that $\gamma$ stops increasing, and let $T$ be the last step at which an increase occurs.
For every subsequent active step, no improvement occurs, so $\mathcal{L}_{\mathrm{best}}$ stays fixed and $q$ increments at each step.
By \cref{eq:curriculum}, $\mathcal{L}_{\mathrm{ref}} = \mathcal{L}_{\mathrm{best}} + \epsilon_{\mathrm{a}}\, q^2$ grows without bound as $q$ increases.
Hence $\mathcal{L}_{\mathrm{ref}}$ eventually exceeds $C \ge \mathcal{L}_{\mathrm{total}}$, so $\mathcal{L}_{\mathrm{total}} < \mathcal{L}_{\mathrm{ref}}$ triggers an increase of $\gamma$---contradicting that $T$ was the last increase.

If $\gamma_{\mathrm{thr}} = 0$, any $\gamma_0 > 0$ already exceeds it, so assume $\gamma_{\mathrm{thr}} > 0$.
Each increase multiplies $\gamma$ by $\rho > 1$, and $\gamma$ is never decreased, so after $N$ increases $\gamma = \rho^{N}\gamma_0$.
By definition, $N \ge \lceil \log_\rho(\gamma_{\mathrm{thr}}/\gamma_0) \rceil + 1 > \log_\rho(\gamma_{\mathrm{thr}}/\gamma_0)$.
Since $\rho > 1$, applying $\rho^{(\cdot)}$ preserves the inequality, so $\rho^N > \gamma_{\mathrm{thr}}/\gamma_0$.
Multiplying both sides by $\gamma_0 > 0$ gives $\rho^N \gamma_0 > \gamma_{\mathrm{thr}}$.
As $\gamma$ does not stall while the scheduler is active, these $N$
increases occur provided the scheduler remains active for sufficiently
many steps.
Since $\gamma$ is nondecreasing, $\gamma > \gamma_{\mathrm{thr}}$ holds thereafter.
\end{proof}

\section{Choice of the violation-aware gate}\label{apdx:gating}



\subsection{Comparison of alternative violation-aware gates}
\label{apdx:gate-alternatives}

\begin{figure}[h]
    \vspace{-0.2cm}
  \centering
  \includegraphics[width=1.0\textwidth]{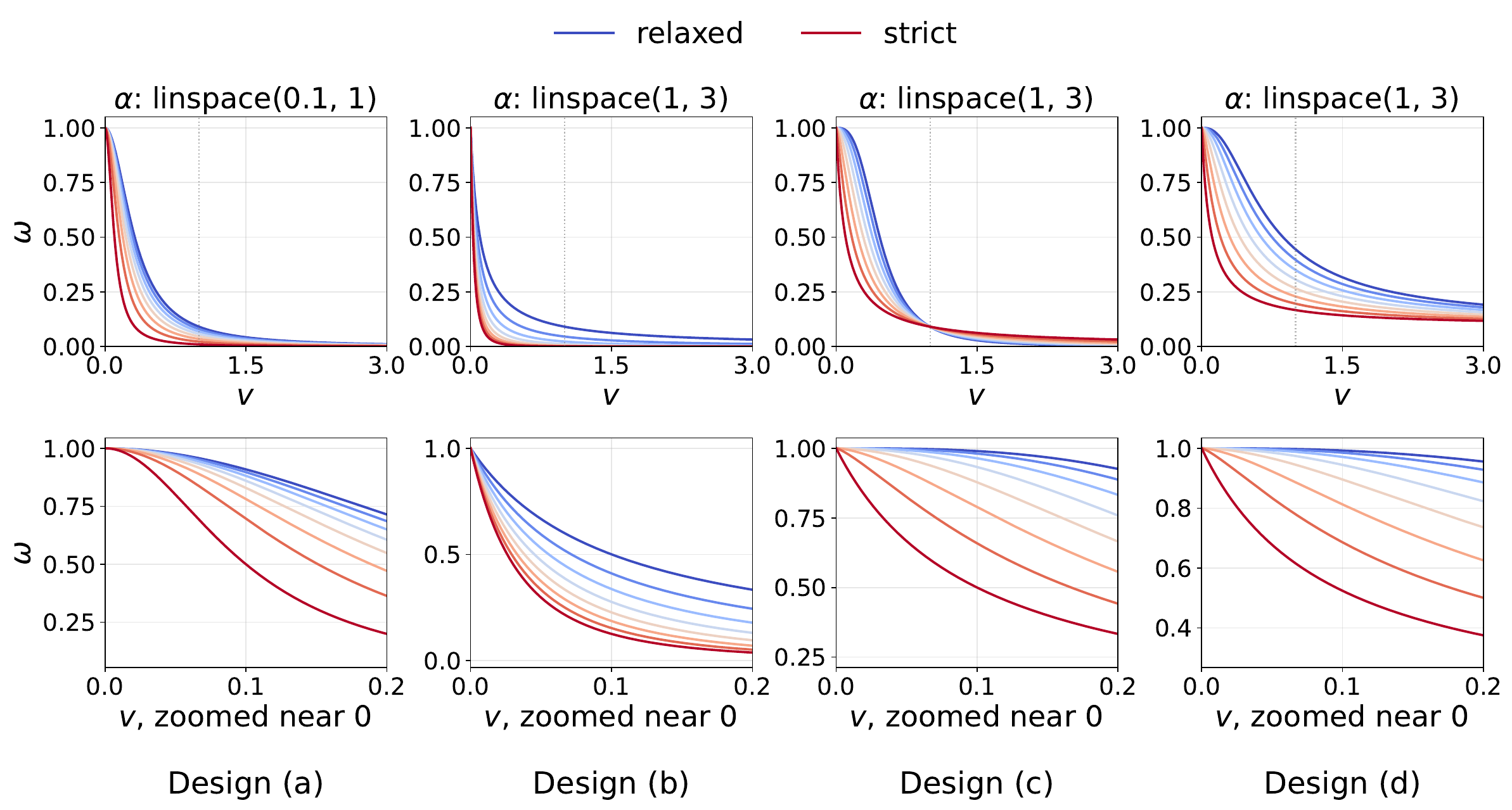}
  \vspace{-0.5cm}
\caption{Comparison of candidate violation-aware gates $\omega$ as a function of the violation $v$\,(top: full view; bottom: zoomed near zero). Colors run from strict\,(red) to relaxed\,(blue) heads. }
\vspace{-0.1cm}
  \label{fig:gate-design}
\end{figure}

We compare the candidate gates by the slope structure they impose near zero violation---a design criterion for spanning strictness, not a claim about learned behavior.
\Cref{fig:gate-design} compares four candidates, and the bottom row zooms into the region where the violation approaches zero.
Design\,(a), $\omega = \alpha/(\alpha + \gamma v^2)$, has a vanishing slope at $v=0$ for every head, so the loss provides no gradient pushing small violations to zero.
Design\,(b), $\omega = (1 + \gamma v)^{-\alpha}$, has a nonzero slope for every head, so all heads penalize even small violations, leaving no spread toward the relaxed end.
Design\,(c), $\omega = 1/(1 + \gamma v^\alpha)$, spreads the slopes well but the ordering collapses: since $v^\alpha = 1$ at $v = 1$ for every $\alpha$, all heads meet there and the ordering flips beyond it.
Design\,(d), $\omega = 1/(1 + \gamma u^\alpha)$ with $u = v/(v+1)$, spreads the slopes well and, since $u < 1$ for all finite $v$, keeps a consistent ordering without collapse.
We adopt Design\,(d), with the exponents spanning $[1, \alpha_{\mathrm{ub}}]$.

\subsection{Gradient stability with respect to penalty weight}
\label{apdx:gradient-stability}

We examine the gradient of the penalty term $\mathcal{P}$ of the proposed loss with respect to the violation.
Let $v=\mathcal{L}_{\mathrm{viol}}$, $u=v/(v+1)$, and $\mathcal{P}(v)=1-\omega$. By the chain rule,
\[
\frac{\partial \mathcal{P}}{\partial v}
=
\frac{\partial \mathcal{P}}{\partial u}
\frac{\partial u}{\partial v}
=
\frac{\alpha\gamma u^{\alpha-1}}{(1+\gamma u^\alpha)^2}
\frac{1}{(v+1)^2}
=
\frac{\alpha\gamma u^{\alpha-1}}
{(1+\gamma u^\alpha)^2(v+1)^2}.
\]

For $v>0$, using $1/u=(v+1)/v$, we obtain
\[
\frac{\partial \mathcal{P}}{\partial v}
=
\frac{\alpha}{u(v+1)^2}
\frac{\gamma u^\alpha}{(1+\gamma u^\alpha)^2}
=
\frac{\alpha}{v(v+1)}
\frac{\gamma u^\alpha}{(1+\gamma u^\alpha)^2}
\le
\frac{\alpha}{4v(v+1)},
\]
where the inequality follows from $x/(1+x)^2\le 1/4$ for $x\ge0$.

By the argument in the proof of \Cref{prop:exact-recovery}, every infeasible rounded point for a given instance satisfies $v \ge \delta > 0$. Consequently,
\[
\frac{\partial \mathcal{P}}{\partial v}
\le
\frac{\alpha}{4\delta(1+\delta)},
\]
which is independent of $\gamma$.
Thus, at infeasible rounded points, the gradient of the penalty with respect to the violation remains bounded as $\gamma$ increases.

At feasible rounded points, the ReLU-based violation term\,(\cref{eq:viol-loss}) contributes zero gradient with respect to the prediction under our PyTorch implementation, which assigns a zero derivative to ReLU at an input of zero. Hence, the penalty term also contributes zero prediction gradient at such feasible points. 
Therefore, increasing $\gamma$ does not cause the penalty gradient with respect to the violation to grow without bound at infeasible rounded points, while the penalty contributes zero prediction gradient at feasible rounded points under our PyTorch implementation. 

We further consider the gradient with respect to the model parameters $\theta$. 
For the penalty term $\mathcal{P}$, the chain rule gives
$$
\nabla_\theta \mathcal{P}
=
\frac{\partial \mathcal{P}}{\partial v}\nabla_\theta v.
$$
Therefore, the bound above does not by itself guarantee bounded parameter gradients.
If the gradient of the violation with respect to the model parameters remains bounded along the training trajectory, i.e., $\|\nabla_\theta v\|\le G$, then at infeasible rounded points,
$$
\|\nabla_\theta \mathcal{P}\|
\le
\frac{\alpha G}{4\delta(1+\delta)},
$$
which is independent of $\gamma$.
For the objective and integrality terms, $\omega$ is detached, so increasing $\gamma$ does not introduce an additional gradient pathway through $\omega$; their gradients are only scaled by $0<\omega\le1$.  
Therefore, boundedness of the full parameter gradient requires the parameter gradients of the objective and integrality terms to remain bounded as well.

\begin{table}[b!]
\centering
\caption{Input features of our bipartite graph representation.}
\vspace{-0.2cm}
\label{tab:input-features}
\small
\begin{tabular}{@{}p{0.25\linewidth} p{0.7\linewidth}@{}}
\specialrule{1pt}{0pt}{2pt}
Definition & Description \\
\specialrule{1pt}{2pt}{2pt}
\multicolumn{2}{@{}l}{\emph{Variable node}} \\
\cmidrule[0.5pt]{1-2} 
$\tilde{c}_i = c_i/\max_j|c_j|$ & Objective coefficient, globally scaled by the largest magnitude. \\[2pt]
$\max_{k\in\mathcal{C}_i}\tilde{a}_{ki}$ & Largest incident constraint coefficient. \\[2pt]
$\min_{k\in\mathcal{C}_i}\tilde{a}_{ki}$ & Smallest incident constraint coefficient. \\[2pt]
$\tfrac{1}{d^v_i}\sum_{k\in\mathcal{C}_i}\tilde{a}_{ki}$ & Mean of the coefficients on incident constraints. \\[2pt]
$\mathrm{std}_{k\in\mathcal{C}_i}\,\tilde{a}_{ki}$ & Standard deviation of the incident constraint coefficients. \\[2pt]
$\mathrm{nrm}(d^v_i)$ & Number of incident constraints. \\[2pt]
$\mathrm{nrm}\!\big(\sum_{k\in\mathcal{C}_i}d^c_k\big)$ & Sum of degrees over incident constraints. \\[2pt]
$\mathrm{nrm}\!\big(\tfrac{1}{d^v_i}\sum_{k\in\mathcal{C}_i}d^c_k\big)$ & Mean degree of neighboring constraints. \\[2pt]
$\tilde{c}_i/\max(d^v_i,1)$ & Objective coefficient per incident constraint. \\[2pt]
$\max_{k\in\mathcal{C}_i}\max_{j\in\mathcal{V}_k}\tilde{c}_j$ & Largest objective coefficient reachable through a shared constraint. \\[2pt]
$\mathrm{rank}(\tilde{c}_i)/n$ & Rank of the objective coefficient among all $n$ variables. \\[2pt]
$\mathbb{I}[\,i\text{ binary}\,]$ & Binary-variable indicator. \\[2pt]
$\mathbb{I}[\,i\text{ integer}\,]$ & Integer-variable indicator. \\[2pt]
\cmidrule[0.5pt]{1-2} 
\multicolumn{2}{@{}l}{\emph{Constraint node}} \\
\cmidrule[0.5pt]{1-2} 
$\tilde{b}_k = b_k/M_k$ & Right-hand side, scaled by the constraint's largest absolute coefficient $M_k$. \\[2pt]
$\max_{i\in\mathcal{V}_k}\tilde{a}_{ki}$ & Largest coefficient in the constraint. \\[2pt]
$\min_{i\in\mathcal{V}_k}\tilde{a}_{ki}$ & Smallest coefficient in the constraint. \\[2pt]
$\tfrac{1}{d^c_k}\sum_{i\in\mathcal{V}_k}\tilde{a}_{ki}$ & Mean of the constraint's coefficients. \\[2pt]
$\mathrm{std}_{i\in\mathcal{V}_k}\,\tilde{a}_{ki}$ & Standard deviation of the constraint's coefficients. \\[2pt]
$\mathrm{nrm}(d^c_k)$ & Number of variables in the constraint. \\[2pt]
$\mathrm{nrm}\!\big(\sum_{i\in\mathcal{V}_k}d^v_i\big)$ & Sum of degrees over member variables. \\[2pt]
$\mathrm{nrm}\!\big(\tfrac{1}{d^c_k}\sum_{i\in\mathcal{V}_k}d^v_i\big)$ & Mean degree of member variables. \\[2pt]
$\mathrm{nrm}\!\big(\tilde{b}_k/\max(d^c_k,1)\big)$ & Right-hand side per member variable. \\[2pt]
$\max_{i\in\mathcal{V}_k}\tilde{c}_i$ & Largest objective coefficient among member variables. \\[2pt]
$\mathrm{nrm}\!\big(\sum_{i\in\mathcal{V}_k}\tilde{c}_i\big)$ & Total objective weight carried by member variables. \\[2pt]
$\dfrac{\tilde{\rva}_k^\top\tilde{\rvc}}{\|\tilde{\rva}_k\|_2\,\|\tilde{\rvc}\|_2}$ & Cosine similarity between the constraint row and the objective. \\[4pt]
\cmidrule[0.5pt]{1-2} 
\multicolumn{2}{@{}l}{\emph{Edge}} \\
\cmidrule[0.5pt]{1-2} 
$\tilde{a}_{ki} = a_{ki}/M_k$ & Constraint coefficient on edge $(k,i)$, scaled per constraint. \\
\specialrule{1pt}{2pt}{0pt}
\end{tabular}
\vspace{-0.2cm}
\end{table}

\section{Implementation details}\label{apdx:Implementation-details}
\subsection{Instance representation} \label{apdx:instance-features}

Each ILP instance is encoded as a variable--constraint bipartite graph, where variable $i$ and constraint $k$ are joined by an edge whenever $a_{ki}\neq0$, following prior studies\,\citep{nair2020solving, kdd_complete, iclr_complete}.
We write $\mathcal{C}_i=\{k : a_{ki}\neq 0\}$ for the constraints incident to variable $i$ and $\mathcal{V}_k=\{i : a_{ki}\neq 0\}$ for the variables in constraint $k$, with degrees $d^v_i=|\mathcal{C}_i|$ and $d^c_k=|\mathcal{V}_k|$.
Without loss of generality, we assume $\rva_k \neq \mathbf{0}$ for every constraint and $\rvc \neq \mathbf{0}$. This ensures all normalizations in \cref{eq:viol-loss,eq:semi-hard-loss} and below are well defined.

Following \citet{lee2026rlsph}, our neural network operates on equilibration-scaled data\,\citep{tomlin1975scaling} to stabilize training under widely varying coefficient scales. 
This scaling multiplies each constraint by a positive scalar while preserving problem equivalence.
It yields $\tilde{a}_{ki}=a_{ki}/M_k$ and $\tilde{b}_k=b_k/M_k$, where $M_k=\max_i|a_{ki}|$.
The objective is scaled by its largest magnitude, $\tilde{c}_i=c_i/\max_j|c_j|$.
At evaluation, predicted solutions are assessed on the original, unscaled problem.

Following common practice\,\citep{PAS, kdd_complete, iclr_complete}, each node is described by features derived from the objective, the constraints, and the graph structure, listed in \Cref{tab:input-features}.
Several statistics are normalized to a bounded range, denoted $\mathrm{nrm}(\cdot)$: nonnegative count features are divided by their maximum over nodes, signed features by the maximum absolute value\,(floored at 1), and nodes with no incident edges receive 0.
Each constraint node receives a sinusoidal positional encoding\,\citep{vaswani2017attention} of its index within the instance, added to its initial embedding with dropout of $0.1$.
All features serve as the node and edge inputs to the network.

\subsection{Network architecture details}\label{apdx:Attention}
\vspace{-0.1cm}

\paragraph{AC layer.}
The weights $s_{ki}$ in \cref{eq:ac-layer} are computed by attention over the constraints incident to $x_i$.
With learnable projections $\mathbf{W}_x$, $\mathbf{W}_b$, an attention vector $\vec{w}$, and $\|$ denoting concatenation,
\begin{equation}\label{eq:attention}
s_{ki} = \frac{\exp\!\big(\mathrm{LeakyReLU}(\vec{w}^\top [\, \mathbf{W}_x \vec{x}_i \,\|\, \mathbf{W}_b \vec{b}_k' \,])\big)}
{\displaystyle\sum_{\ell :\, a_{\ell i}\neq 0} \exp\!\big(\mathrm{LeakyReLU}(\vec{w}^\top [\, \mathbf{W}_x \vec{x}_i \,\|\, \mathbf{W}_b \vec{b}_\ell' \,])\big)}.
\end{equation}

The normalization over $\{\ell : a_{\ell i} \neq 0\}$ ensures $s_{ki} \in [0,1]$ and $\sum_{k:\, a_{ki}\neq 0} s_{ki}=1$, as required in \cref{eq:ac-layer}.
The softmax weights in \cref{eq:attention} are positive at finite logits, so weights on inactive incident constraints vanish only in the limit. 
In practice, to keep the term $s_{ki}/a_{ki}$ bounded, we clamp $|a_{ki}|$ from below at $\epsilon = 10^{-2}$ in the divisor.
The implementation therefore approximates the recovery operator of \Cref{lem:scalar-identity}, and we regard it as an inductive bias toward that operator\,(\Cref{sec:AC-layer}).


The functions $\varphi$ and $\psi$ in \cref{eq:ac-layer} are single linear layers that project $\mathbb{R}^d$ to one $d$-dimensional vector per attention head.
The aggregated messages of all heads are averaged before the update function $\phi$, which applies layer normalization followed by two linear layers with hidden size $2d$, a LeakyReLU\,(slope $0.2$), and dropout of $0.1$ in between.

\vspace{-0.2cm}
\paragraph{Conditioning and decoders.}

The strictness factors are initialized by applying the sigmoid to $H$ values evenly spaced over $[-1, 1]$.
$\mathrm{MLP}_{\mathrm{dec}}$ and $\mathrm{MLP}_{\mathrm{cmp}}$ share the same architecture but not the parameters: two hidden layers of size $d$ with ReLU activations and dropout of $0.1$, followed by a linear layer with scalar output.
$\mathrm{MLP}_p$ maps the scalar $\tau_h$ through two linear layers with a ReLU in between, followed by layer normalization.
$\mathrm{MLP}_o$ applies layer normalization to its input, followed by two linear layers with a LeakyReLU\,(slope $0.2$) and dropout of $0.1$ in between.
The function $\sigma$ is the sigmoid for binary variables and, for general integer variables, $\sigma(z) = l_i + \mathrm{softplus}(z)$, clamped at the upper bound $u_i$ when it is finite; variables without a finite lower bound are not supported.

\begin{algorithm}[h]
\caption{Training under the feasibility-centric curriculum}
\label{alg:curriculum}
\begin{algorithmic}[1]
\STATE \textbf{Input:} ILP instance, total steps $T_{\mathrm{total}}$, initial penalty weight $\gamma_0$,
growth factor $\rho > 1$, easing rate
$\epsilon_{\mathrm{a}} > 0$,
window unit $T_{\mathrm{u}}$
\STATE \textbf{Initialize:} $\gamma \leftarrow \gamma_0$,\quad
$\mathcal{L}_{\mathrm{best}} \leftarrow \infty$,\quad $\mathcal{L}_{\mathrm{ref}} \leftarrow \infty$, \quad $q \leftarrow 0$
\FOR{each training step $t$}
  \STATE $\hat{\rvx}, \hat{\rvx}_{\mathrm{cmp}} \leftarrow$ predicted solutions from the model
  \STATE $\eta_{\mathrm{o}} \leftarrow \min(1,\ 2t/T_{\mathrm{u}})$
  \STATE $\eta_{\mathrm{i}} \leftarrow \min(1,\ t/T_{\mathrm{u}})$
  \STATE compute $\mathcal{L}_{\mathrm{total}}$ using $\eta_{\mathrm{o}}$, $\eta_{\mathrm{i}}$ and current $\gamma$  \hfill \COMMENT{\Cref{eq:warmup-ramp}} 
  \STATE update model parameters by backpropagating $\mathcal{L}_{\mathrm{total}}$
  \IF{$ T_{\mathrm{u}} < t < T_{\mathrm{total}} - T_{\mathrm{u}}$ }
  \IF{$\mathcal{L}_{\mathrm{total}} < \mathcal{L}_{\mathrm{ref}}$}
    \STATE $q \leftarrow 0$
    \STATE $\gamma \leftarrow \rho\,\gamma$
    \STATE $\mathcal{L}_{\mathrm{best}} \leftarrow$ loss re-evaluated at the new $\gamma$ with the current $\hat{\rvx}$ and $\hat{\rvx}_{\mathrm{cmp}}$
    \STATE $\mathcal{L}_{\mathrm{ref}} \leftarrow  \mathcal{L}_{\mathrm{best}}$
  \ELSE
    \STATE $q \leftarrow q + 1$
    \STATE $\mathcal{L}_{\mathrm{ref}} \leftarrow  \mathcal{L}_{\mathrm{best}} + \epsilon_{\mathrm{a}} q^2$ 
  \ENDIF
  \ENDIF
\ENDFOR
\end{algorithmic}
\end{algorithm}

\vspace{-0.1cm}
\subsection{Training details}\label{apdx:curriculum}
\vspace{-0.1cm}

Following \citet{iclr_complete}, we adopt a cosine annealing learning-rate schedule with warm restarts~\citep{sgdr}, which periodically decays the learning rate and then raises it again, sweeping across a wide range of learning rates.
A single unit $T_{\mathrm{u}}$ in \Cref{alg:curriculum} defines the warmup length, the restart period, and the $\gamma$-freezing window, keeping the schedule controlled by one interval.
In particular, $T_{\mathrm{wu}}$ in \Cref{sec:curriculum} coincides with $T_{\mathrm{u}}$.
We set $T_{\mathrm{u}}$ to $10\%$ of the total steps.
A linear warmup ramps up the learning rate and the warmup factors over the first $T_{\mathrm{u}}$ steps, and the restart period is $T_0 = T_{\mathrm{u}}$ with $T_{\mathrm{mult}}=1$.
Gradients are clipped to unit norm.
The curriculum penalty scheduler is kept inactive during the first and last $T_{\mathrm{u}}$ steps; $\gamma$ thus grows only after early training stabilizes and before final convergence.
We use the initial penalty weight $\gamma_0=10$, the growth factor $\rho = 1.02$, and the easing rate $\epsilon_{\mathrm{a}} = 10^{-8}$.
We select the model checkpoint by FR on the validation set, with the average objective value over feasible instances as a tiebreaker.
A checkpoint is saved only when the model finds a feasible solution on the validation set; if none is ever saved, the final checkpoint is evaluated.

\section{Setup details}\label{apdx:setup}


\vspace{-0.2cm}

\paragraph{Dataset sizes.} 

All instances are obtained from the official Distributional MIPLIB release\footnote{\url{https://huggingface.co/datasets/weiminhu/D-MIPLIB}}.
\Cref{tab:instance-sizes} shows the average instance sizes per dataset. 
Distributional MIPLIB~\citep{huang2024distributional} labels a distribution \emph{Very Hard} when none of its instances is solved to optimality within one hour.
The \emph{Very Hard2} distributions have twice as many variables as the corresponding \emph{Very Hard} ones.
Middle-Mile Consolidation Network\,(MMCN)~\citep{greening2023lead}, a real-world domain with general integer variables, is evaluated only in \Cref{apdx:exp-integer}.
Within Distributional MIPLIB, our evaluation spans eight datasets: four domains, each at two tiers.


\begin{table}[h]
\centering
\caption{Average instance sizes per benchmark and hardness tier.}
\vspace{-0.2cm}
\label{tab:instance-sizes}
\small
\begin{tabular}{ccccc}
\specialrule{1pt}{0pt}{2pt}
Domain & Hardness & \#Variables\,(binary) & \#Variables\,(integer) & \#Constraints \\
\specialrule{1pt}{2pt}{2pt}   
\multirow{2}{*}{MIS} & Very Hard  & 6{,}000  & 0 & 23{,}994.82 \\
                     & Very Hard2 & 12{,}000 & 0 & 48{,}009.62 \\
\cmidrule[0.5pt](l{0.3em}r{0.4em}){1-5} 
\multirow{2}{*}{CA}  & Very Hard  & 4{,}000  & 0 & 2{,}676.32 \\
                     & Very Hard2 & 8{,}000  & 0 & 5{,}354.08 \\
\cmidrule[0.5pt](l{0.3em}r{0.4em}){1-5} 
\multirow{2}{*}{SC}  & Very Hard  & 4{,}000  & 0 & 5{,}000 \\
                     & Very Hard2 & 8{,}000  & 0 & 5{,}000 \\
\cmidrule[0.5pt](l{0.3em}r{0.4em}){1-5} 
\multirow{2}{*}{MMCN} & Medium & 1{,}156.94  & 263.23 & 437.81 \\
                      & Hard   & 2{,}074.76  & 346.39 & 642.57 \\
\specialrule{1pt}{2pt}{0pt}
\end{tabular}
\vspace{-0.2cm}
\end{table}

\paragraph{Hyperparameters.} 

We distinguish hyperparameters shared across datasets used in the main experiments from those set per dataset.
All hyperparameters were selected on the CA-VH validation set and reused for the other datasets, with only those in \Cref{tab:hyperparams} adjusted where necessary.
The shared hyperparameters are as follows:
all training-related hyperparameters specified in \Cref{apdx:curriculum},
100 training epochs,
the exponent upper bound $\alpha_{\mathrm{ub}} = 3$,
the number of trade-off heads $H = 8$,
the hidden size $d = 32$,
eight attention heads per AC layer,
and the AdamW optimizer with learning rate $3 \times 10^{-4}$ and weight decay $10^{-2}$.
Single-seed experiments use seed 1; experiments reported over multiple training seeds use seeds 1--3.
\Cref{tab:hyperparams} lists the hyperparameters that differ across datasets.
SC-VH performs best with a single AC layer; DiffILO likewise uses its smallest depth for SC, suggesting that shallow models suit this domain.
The integrality weight $\lambda$ is set per domain using the validation set, though performance is stable over a broad range of $\lambda$\,(\Cref{apdx:sensitivity}).

\begin{table}[h]
\centering
\vspace{-0.1cm}
\caption{Hyperparameters that differ across datasets.}
\vspace{-0.2cm}
\label{tab:hyperparams}
\small
\begin{tabular}{lcccl}
\specialrule{1pt}{0pt}{2pt}
\multirow{2}{*}[-3pt]{Hyperparameter} &
\multicolumn{3}{c}{Dataset} & 
\multirow{2}{*}[-3pt]{Description} \\ 
\cmidrule[0.5pt](l{0.3em}r{0.4em}){2-4} 
 & MIS-VH & CA-VH & SC-VH &  \\
\specialrule{1pt}{2pt}{2pt}
num\_layers       & 4   & 4   & 1   & Number of AC layers. \\
$\lambda$         & 0.5 & 0.5 & 0.1 & Weight of the integrality term. \\
\specialrule{1pt}{2pt}{0pt}
\end{tabular}
\vspace{-0.1cm}
\end{table}

\paragraph{ILP solvers.}
Because our evaluation targets primal solution quality rather than proofs of optimality, we configure both solvers to focus on finding better primal solutions, following \citet{PAS, huang2024contrastive, iclr_complete}: \texttt{MIPFocus}\,$=1$ in Gurobi and the aggressive heuristic emphasis in SCIP.
This strengthens the solvers on the axis we compare.
All solver runs are restricted to a single thread, following \citet{PAS}; the public implementations of DDIM~\citep{kdd_complete} and DiffILO~\citep{iclr_complete} likewise adopt this setting.
LP-R solves the LP relaxation with Gurobi under the same settings and rounds the solution to the nearest integers.
All remaining parameters for the ILP solvers stay at their defaults.
Following \citet{iclr_complete}, the trust region is imposed as the constraint $\|\rvx - \hat{\rvx}\|_1 \le \Delta$ for the entire run, so Start+TR is a restricted primal search that does not preserve global optimality, unlike Start alone.
The trust-region radius in \Cref{sec:exp-acceler} is $\Delta = 1{,}560$ on MIS, $1{,}040$ on CA, and $800$ on SC, obtained from DiffILO's per-domain ratios of $\Delta$ to the number of variables\,(0.13, 0.13, and 0.1, respectively).

\vspace{-0.2cm}

\paragraph{Computing environment.} 

All experiments run on a machine equipped with two AMD EPYC 7302 CPUs @ 3.0\,GHz, 2048\,GB of RAM, and three NVIDIA A100 GPUs.
Our implementation is based on PyTorch 2.6.0, torch\_geometric 2.7.0, and torch\_sparse 0.6.18.
We use Gurobi 13.0.2 and SCIP 10.0 as ILP solvers.
Each learned method uses a single GPU and restricts PyTorch to a single CPU thread at inference.

\vspace{-0.2cm}
\paragraph{Measurement details.}
TTP covers all computation from loading the ILP instance to producing the rounded candidates, including input-feature construction, graph building, and model inference; the subsequent feasibility check and best-candidate selection are excluded for all methods alike.
Timings are end-to-end wall-clock with no warm-up excluded.
TTM is extracted from the solver logs for both solvers; since Gurobi's log timestamps have a one-second resolution, SCIP's finer-grained log is forward-filled onto the same one-second grid for consistency.
For a run with incumbent value $z_t$ at time $t$, we compute $\operatorname{PI} = \sum_{t=1}^{T} \operatorname{pg}(z_t)$ with $T = 3600$ seconds and a one-second grid, where $\operatorname{pg}$ is the primal gap evaluated against the per-instance best objective value.
Following \citet{berthold2013measuring,huang2024contrastive}, $\operatorname{pg}$ is set to 1 when no incumbent exists or when $z_t$ and the reference differ in sign.
For warm-started runs, the timings include LibrAx's TTP, so no incumbent exists during the first TTP seconds.

\section{Additional results} \label{apdx:additional-exp}
\vspace{-0.1cm}

\subsection{Training cost comparison} \label{apdx:training-cost}

All learned baselines are trained on each domain with their default settings, with two resource-driven exceptions.
First, DiffILO's default 1{,}200 epochs on MIS would require over 400 hours of training, as estimated from the measured per-epoch cost, which is impractical.
We instead cap training at 150 epochs\,($\approx$54 hours), still over $15\times$ LibrAx's training budget; its training loss shows no improvement over the final 20\% of training.
Second, DDIM's training batch sizes are adjusted to fit GPU memory: for CISP pretraining, 16 on SC; for diffusion training, 16 on MIS and SC.

\Cref{tab:training-cost} summarizes the resulting training costs.
Following \citet{iclr_complete}, data collection\,(DC) denotes the machine time spent obtaining labels with an ILP solver on training and validation instances, and we count it toward the total training cost.
We extend DC to include feature preprocessing performed in advance.
For DDIM, DC comprises label collection plus input-graph construction per instance; following its default setting, labels are collected by solving each instance under a 1{,}000-second time limit.
For DiffILO, DC corresponds to its feature preprocessing.
LibrAx computes features on the fly, so their cost is included in its training time.
Overall, the training costs of DDIM and DiffILO exceed LibrAx's on every domain, by 46$\times$ and 11$\times$ on average\,(geometric mean).
DDIM's gap stems from label collection, which LibrAx's unsupervised training avoids.

\begin{table}[h]
\centering
\vspace{-0.2cm}
\caption{Training cost in hours. Data collection\,(DC) covers feature preprocessing performed in advance and label generation by a solver for supervised methods; DC is cumulative machine time, summed over instances. The lowest total per domain is in bold.}
\vspace{-0.2cm}
\label{tab:training-cost}
\small
\renewcommand{\arraystretch}{0.9}
\begin{tabular}{ccrrrrrrrrr}
\specialrule{1pt}{0pt}{2pt}
\multirow{2}{*}[-3pt]{Approach} & \multirow{2}{*}[-3pt]{Method} & \multicolumn{3}{c}{MIS-VH} & \multicolumn{3}{c}{CA-VH} & \multicolumn{3}{c}{SC-VH} \\
\cmidrule[0.5pt](l{0.3em}r{0.4em}){3-5}\cmidrule[0.5pt]
(l{0.3em}r{0.4em}){6-8}\cmidrule[0.5pt](l{0.3em}r{0.4em}){9-11}
  &   & DC & Train & Total & DC & Train & Total & DC & Train & Total \\
\specialrule{1pt}{2pt}{2pt}   
Supervised   & DDIM    & 309.8 & 1.4   & 311.2 & 254.1 & 0.7 & 254.8 & 253.1 & 3.8   & 256.9 \\
\cmidrule[0.5pt](l{0.3em}r{0.4em}){1-11} 
\multirow{2}{*}{Unsupervised} & DiffILO & 0.7   & 54.0 & 54.7   & 0.1   & 68.7 & 68.8   & 0.7   & 75.7 & 76.4 \\
             & LibrAx  & 0.0    & 3.7  & \textbf{3.7}  & 0.0 &  1.8  & \textbf{1.8}    & 0.0 & 30.9 & \textbf{30.9} \\
\specialrule{1pt}{2pt}{0pt}
\end{tabular}
\end{table}


\subsection{Comparison with solvers under short time budgets} \label{apdx:short-budget}

\Cref{tab:short-budget} compares LibrAx with learning-free methods under short time budgets.
We run Gurobi and SCIP with a 2-second time limit and additionally run SCIP-R, which uses SCIP's LP rounding heuristic with infeasibility recovery.
To enable a consistent comparison across ILP domains, we focus on generic methods rather than problem-specific hand-crafted heuristics.
Under the 2-second budget, LibrAx achieves lower PG than Gurobi on all domains and tiers. 
Compared with SCIP, LibrAx achieves lower PG on MIS and SC, while SCIP performs better on CA. 
SCIP-R yields substantially higher PG than LibrAx across all datasets.
On SC, it restores full feasibility unlike LP-R and improves solution quality, but still remains behind LibrAx, showing that infeasibility recovery mitigates the limitations of LP rounding without closing the quality gap.

\begin{table}[h]
\centering
\caption{Comparison with learning-free baselines. Gurobi and SCIP are evaluated with a 2-second time limit, while SCIP-R uses SCIP's LP rounding heuristic with infeasibility recovery.}
\vspace{-0.2cm}
\label{tab:short-budget}
\small
\renewcommand{\arraystretch}{0.9}
\setlength{\tabcolsep}{5pt}
\begin{tabular}{c rrrr rrrr rrrr}
\specialrule{1pt}{0pt}{2pt}
\multirow{3}{*}[-5pt]{Method} & \multicolumn{4}{c}{MIS} & \multicolumn{4}{c}{CA} & \multicolumn{4}{c}{SC} \\
 \cmidrule[0.5pt](l{0.3em}r{0.4em}){2-5} 
 \cmidrule[0.5pt](l{0.3em}r{0.4em}){6-9} 
 \cmidrule[0.5pt](l{0.3em}r{0.4em}){10-13} 
 & \multicolumn{2}{c}{VH} & \multicolumn{2}{c}{VH2}
 & \multicolumn{2}{c}{VH} & \multicolumn{2}{c}{VH2}
 & \multicolumn{2}{c}{VH} & \multicolumn{2}{c}{VH2} \\
\cmidrule[0.5pt](l{0.3em}r{0.4em}){2-3} 
\cmidrule[0.5pt](l{0.3em}r{0.4em}){4-5} 
\cmidrule[0.5pt](l{0.3em}r{0.4em}){6-7} 
\cmidrule[0.5pt](l{0.3em}r{0.4em}){8-9} 
\cmidrule[0.5pt](l{0.3em}r{0.4em}){10-11} 
\cmidrule[0.5pt](l{0.3em}r{0.4em}){12-13} 
 & FR\,$\uparrow$ & PG\,$\downarrow$ & FR\,$\uparrow$ & PG\,$\downarrow$ & FR\,$\uparrow$ & PG\,$\downarrow$ & FR\,$\uparrow$ & PG\,$\downarrow$ & FR\,$\uparrow$ & PG\,$\downarrow$ & FR\,$\uparrow$ & PG\,$\downarrow$ \\
\specialrule{1pt}{2pt}{2pt}   
Gurobi\,(2s) & 100 & 19.2 & 100 & 20.8 & 100 & 26.1 & 100 & 25.6 & 100 & 96.3 & 100 & 97.7 \\
SCIP\,(2s) & 100 & \underline{7.4} & 100 & \underline{7.5} & 100 & \textbf{19.1} & 100 & \textbf{18.5} & 100 & 99.9 & 100 & 100.0 \\
SCIP-R & 100 & 99.3 & 100 & 99.4 & 100 & 95.9 & 100 & 95.9 & 100 & \underline{80.1} & 100 & \underline{82.0} \\
LibrAx & 100 & \textbf{6.5} & 100 & \textbf{5.9} & 100 & \underline{20.0} & 100 & \underline{20.3} & 100 & \textbf{45.7} & 100 & \textbf{57.1} \\
\specialrule{1pt}{2pt}{0pt}
\end{tabular}
\end{table}

Table~\ref{tab:scip-short-budget} further compares LibrAx with SCIP over several short time budgets.
With fixed budgets of 0.5--2\,s, LibrAx remains better on MIS and SC, while SCIP is better on CA.
The matched-time comparison additionally accounts for LibrAx's total time, including TTP, feasibility checking, and candidate selection.
At these dataset-specific budgets, LibrAx achieves substantially lower PG across all six settings under the stated hardware setup.
These results distinguish the two comparisons: SCIP approaches LibrAx on MIS and is better on CA under fixed 0.5--2\,s budgets, while LibrAx produces stronger solutions when SCIP is restricted to the same end-to-end wall-clock time.

\begin{table}[h]
\centering
\caption{Comparison with SCIP under short time budgets. 
Each entry reports PG\,($\downarrow$), except the last row, which reports LibrAx's total inference time in seconds. 
MT denotes a matched-time run, where SCIP's time limit is set to LibrAx's total inference time for each dataset.
All reported settings attain 100\% FR.}
\vspace{-0.2cm}
\label{tab:scip-short-budget}
\small
\renewcommand{\arraystretch}{0.9}
\setlength{\tabcolsep}{6pt}
\begin{tabular}{c rr rr rr}
\specialrule{1pt}{0pt}{2pt}
\multirow{2}{*}[-3pt]{Method}
& \multicolumn{2}{c}{MIS}
& \multicolumn{2}{c}{CA}
& \multicolumn{2}{c}{SC} \\
\cmidrule[0.5pt](l{0.3em}r{0.4em}){2-3}
\cmidrule[0.5pt](l{0.3em}r{0.4em}){4-5}
\cmidrule[0.5pt](l{0.3em}r{0.4em}){6-7}
& VH & VH2
& VH & VH2
& VH & VH2 \\
\specialrule{1pt}{2pt}{2pt}

SCIP\,(0.5s)
& 10.1 & 99.9
& 19.1 & 18.5
& 99.9 & 100.0 \\

SCIP\,(1s)
& 7.4 & 99.1
& 19.1 & 18.5
& 99.9 & 100.0 \\

SCIP\,(2s)
& 7.4 & 7.5
& 19.1 & 18.5
& 99.9 & 100.0 \\

SCIP\,(MT)
& 100.0 & 100.0
& 100.0 & 100.0
& 99.9 & 100.0 \\

LibrAx
& 6.5 & 5.9
& 20.0 & 20.3
& 45.7 & 57.1 \\

\cmidrule[0.5pt](l{0.1em}r{0.1em}){1-7}
LibrAx total time (s)
& 0.129 & 0.284
& 0.060 & 0.104
& 1.210 & 2.567 \\

\specialrule{1pt}{2pt}{0pt}
\end{tabular}
\vspace{-0.2cm}
\end{table}

\subsection{Loss--solution alignment} \label{apdx:alignment}

\begin{figure}[h]
    \vspace{-0.2cm}
  \centering
  \includegraphics[width=0.95\textwidth]{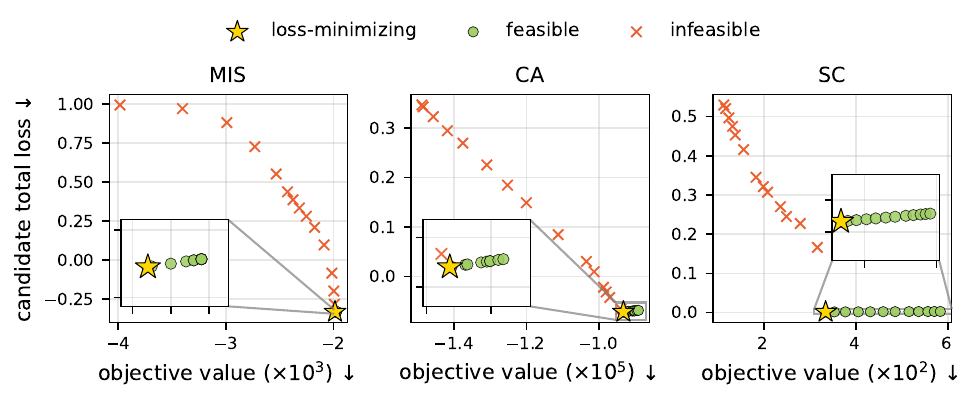}
  \vspace{-0.3cm}
    \caption{Candidate loss versus objective value per domain on the VH tier, evaluated at the final penalty weight. Insets magnify the feasible cluster. The star marks the loss-minimizing candidate, which is feasible on every instance. For clarity, only candidates from the original-form decoder are shown; the plotted instance is drawn at random.}
  \vspace{-0.2cm}
\label{fig:loss-align}
\end{figure}

\Cref{fig:loss-align} visualizes how the loss ranks the candidates in the finite pool produced by the inference sweep, on an instance drawn at random from each domain.
For every rounded candidate, we compute the candidate loss---the semi-hard loss averaged over the $H$ training exponents\,($\eta = 1$)---at the final penalty weight $\gamma$ reached by the curriculum.
Among feasible candidates the ranking is fixed by construction: the gate is fully open\,($\omega = 1$) and the integrality term vanishes at integer points, so the loss reduces to the normalized objective.
We therefore focus on how infeasible candidates are ranked relative to feasible ones, and make two observations across all test instances.
First, the loss-minimizing candidate, marked by the star in \Cref{fig:loss-align}, is feasible on every instance and domain.
Second, the feasible candidates are separated from the infeasible ones in loss on every instance on MIS and SC and on 98\% of CA instances.
These observations are consistent with the large values of $\gamma$\,(\Cref{apdx:train-curve}), at which the gate approaches the 0/1 switch of the hard-constrained regime discussed in \Cref{sec:loss-prelim}.
This pushes infeasible candidates above the feasible cluster.

\subsection{Penalty-weight dilemma of soft-constrained losses} \label{apdx:diffilo-mu}
\vspace{-0.1cm}

DiffILO trains with a soft-constrained loss whose penalty term scales linearly with the penalty weight, and its exactness guarantee\,(Theorem 3 of \citet{iclr_complete}) holds only for a sufficiently large weight.
DiffILO's penalty-weight update rule\,(Eq.\,(27)) does not include a cap, whereas its public implementation adapts the weight during training with a domain-specific upper bound.
We first inspect the penalty weight at the end of training.
On MIS and CA, the penalty weight sits at the implementation's default cap\,($150$ and $10$, respectively) and no feasible solution is produced.
On SC, it remains at $3.68$, below the cap of $5.0$, and training succeeds.
These caps might suffice for the instance distributions evaluated by \citet{iclr_complete}, with $1{,}500$--$2{,}000$ variables, whereas the VH distributions have $4{,}000$--$6{,}000$ variables\,(\Cref{tab:instance-sizes}).
Since the threshold required by the guarantee is instance-dependent, a cap set for one distribution can fall short of it on another.

We retrain DiffILO on MIS with the cap removed, matching the uncapped update rule in Eq.\,(27) of the published paper.
The penalty weight grows to $1.5 \times 10^{4}$, and training converges to feasible solutions with almost no objective value\,(FR 100\% and PG 99.8\% on MIS-VH), indicating that the penalty term dominates the loss in this setting.
This also illustrates the penalty-weight dilemma: the cap guards against penalty dominance but can be insufficient to attain feasibility.
\Cref{tab:diffilo-cap} reports test-set performance for a sensitivity sweep over cap values spanning the implementation default of 150 to the penalty weight reached by the uncapped update rule (approximately $1.5\times10^4$).
An intermediate cap of $500$, which performs best on the validation set, recovers 100\% feasibility and improves PG to 9.5\%.
Smaller and larger caps lead respectively to infeasibility and severe degradation in solution quality.
The cross-benchmark results in \Cref{apdx:cross-benchmark} further suggest that this sensitivity is not explained solely by asymmetric benchmark tuning: LibrAx transfers to the MIS and CA datasets used by DiffILO without changing its penalty-related hyperparameters and maintains full feasibility across all three seeds.

\begin{table}[h]
\centering
\caption{Sensitivity of DiffILO to the penalty-weight cap on MIS-VH, with LibrAx for reference.}
\vspace{-0.2cm}
\setlength{\tabcolsep}{8pt}
\label{tab:diffilo-cap}
\small
\begin{tabular}{ccccccc}
\specialrule{1pt}{0pt}{2pt}
\multirow{2}{*}[-3pt]{Metric} & \multicolumn{5}{c}{DiffILO: cap for penalty weight} & \multirow{2}{*}[-3pt]{LibrAx} \\
\cmidrule[0.5pt](l{0.3em}r{0.4em}){2-6}
 & $150$ & $500$ & $1500$ & $5000$ & $\infty$ & \\
\specialrule{1pt}{2pt}{2pt}   
FR\,$\uparrow$ & 0 & 100 & 95 & 100 & 100 & 100 \\
PG\,$\downarrow$ & 100.0 & 9.5 & 51.9 & 99.8 & 99.8 & 6.5 \\
\specialrule{1pt}{2pt}{0pt}
\end{tabular}
\vspace{-0.2cm}
\end{table}

The sensitivity sweep also highlights a limitation of controlling the feasibility--objective trade-off through a single training-time penalty configuration: different operating points would require different penalty settings and thus separate training runs for DiffILO.
\Cref{apdx:ind-alpha} provides complementary evidence for the benefit of jointly learned heterogeneous heads: an ensemble of independently trained single-head models spanning different trade-offs underperforms a jointly trained multi-head model.
This suggests that replacing joint trade-off learning with separately trained operating-point models would incur additional tuning and training cost while foregoing the benefit of joint learning. 
\Cref{apdx:w_soft} further isolates the loss form within LibrAx's architecture, showing that a soft-constrained loss remains susceptible to the penalty-weight dilemma, albeit partly alleviated by the trade-off spectrum and the penalty scheduler. 
Together, these results suggest that the sensitivity arises from controlling the feasibility--objective trade-off through the penalty scale itself.



\vspace{-0.2cm}
\subsection{Cross-benchmark transferability with fixed penalty settings}
\label{apdx:cross-benchmark}
\vspace{-0.1cm}

As noted by the Distributional MIPLIB work\,\citep{huang2024distributional}, learning-based MILP methods often use independently generated problem distributions, making cross-method comparisons difficult.
This pattern is also evident across recent ILP solution predictors such as DDIM and DiffILO, which use different configurations within the same problem classes.
To assess benchmark-specific penalty tuning, we evaluate LibrAx on the MIS and CA datasets used by DiffILO, the two domains where DiffILO loses feasibility when transferred to the Distributional MIPLIB setting under its original penalty configuration.
Following DiffILO's data protocol, we use 240 instances for training, 60 for validation, and 100 for testing.
We keep all LibrAx hyperparameters unchanged except for the number of training epochs, which is adjusted to account for the smaller training set.
In particular, all penalty-related hyperparameters remain unchanged.
Under this setting, the average training time of LibrAx is 1.7 hours on MIS and 2.6 hours on CA.

Across three training seeds, LibrAx maintains 100\% feasibility on both datasets, with a mean objective of $669.4 \pm 0.3$ on MIS and $16{,}163.9 \pm 514.2$ on CA\,(mean $\pm$ std across seeds).
From Figure~4 of the original DiffILO paper, DiffILO's standalone objectives are visually concentrated around 650--680 on MIS, with two test instances yielding no feasible solution, and roughly 17,000--19,000 on CA.
DiffILO loses feasibility on MIS and CA when transferred to the Distributional MIPLIB setting under its original penalty configuration.
In contrast, LibrAx maintains full feasibility on both DiffILO datasets across all three seeds without changing the penalty-related hyperparameters used in the Distributional MIPLIB setting.
The same penalty-related hyperparameters are shared across all three Distributional MIPLIB domains\,(see \Cref{apdx:curriculum} and \Cref{tab:hyperparams}).
These results suggest that LibrAx is less reliant on benchmark-specific penalty tuning.


\vspace{-0.1cm}
\subsection{Training dynamics under penalty-weight growth} \label{apdx:train-curve}
\vspace{-0.1cm}

\begin{figure}[h]
    \vspace{-0.2cm}
  \centering
  \includegraphics[width=0.95\textwidth]{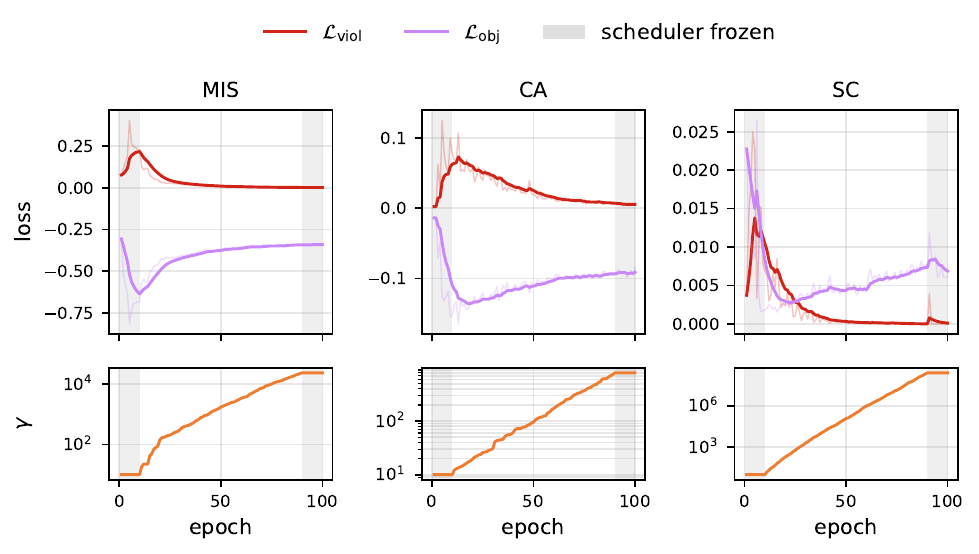}
  \vspace{-0.3cm}
\caption{Training dynamics on MIS, CA, and SC. Top: training loss; bottom: penalty weight $\gamma$\,(log scale). Shaded regions mark the scheduler's freeze windows.}
\vspace{-0.4cm}
  \label{fig:train-curve}
\end{figure}

\Cref{fig:train-curve} shows the training loss and the penalty weight $\gamma$ during training on each domain. Each point is a snapshot of the last batch of an epoch; we overlay an exponential moving average\,($\alpha=0.8$) for readability.
Shaded regions mark the warmup and cooldown windows of the curriculum scheduler, during which $\gamma$ is frozen.
In the initial freeze window, the violation loss stays low because the objective and integrality terms are barely active with the small warmup factors.
As the warmup factors grow, the objective term pushes the violation loss up.
Once the scheduler activates, increasing $\gamma$ progressively strengthens the feasibility enforcement, and the violation loss is driven back down for the remainder of training.
The scheduler drives $\gamma$ to large final values\,($\gamma \approx 2.4 \times 10^{4}$ on MIS, $8.0 \times 10^{2}$ on CA, and $2.4 \times 10^{8}$ on SC).
Since the violation penalty enters only through the bounded gate $\omega \in (0,1]$\,(\cref{eq:viol-loss}), this growth sharpens the feasibility pressure without inflating the loss scale.
This contrasts with soft-constrained losses, where the penalty scales linearly with the weight and can dominate the loss, as observed for DiffILO\,(\Cref{apdx:diffilo-mu}) and for the soft-constrained variant under the same pipeline as LibrAx\,(\Cref{apdx:w_soft}).

\subsection{Trained strictness factors and the swept spectrum}
\label{apdx:spectrum-instance}
\vspace{-0.1cm}

\begin{figure}[h]
    \vspace{-0.3cm}
  \centering
  \includegraphics[width=0.95\textwidth]{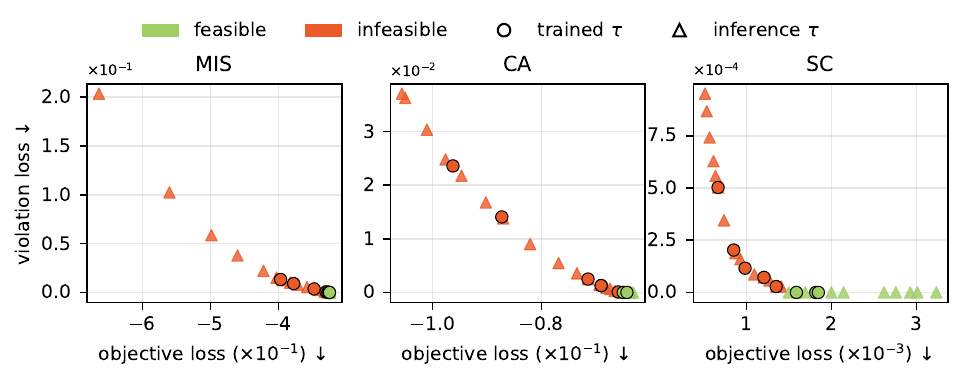}
  \vspace{-0.3cm}
\caption{The feasibility--objective trade-off spectrum swept on the VH test instance drawn at random per domain.
Circles mark the $H\!=\!8$ trained strictness factors; triangles mark 25 inference values.
Candidates from the original-form decoder are shown for clarity.}
  \vspace{-0.4cm}
\label{fig:spectrum-instance}
\end{figure}

\Cref{fig:spectrum-instance} visualizes the candidate pool for a single test instance per domain in the violation--objective plane, comparing the $H\!=\!8$ trained strictness factors against 25 inference values.
Two key patterns emerge across all domains.
First, the candidates trace a trade-off curve on the plotted instances: reducing the violation consistently comes at the cost of objective quality, without crossings.
This is consistent with the Spearman correlations reported in \Cref{sec:exp_ctrl}, which indicate that both the violation and the objective are nearly monotone in $\tau$.
Second, the inference values smoothly interpolate between the trained factors and extrapolate beyond them at both ends along the same curve; the trained factors span $[0.24, 0.77]$ on MIS, $[0.16, 0.77]$ on CA, and $[0.24, 0.72]$ on SC.
Extrapolating toward the relaxed end yields candidates with larger violations, whereas extrapolating toward the strict end produces feasible candidates that sacrifice objective quality.

\subsection{Fixed-point variants with matched candidate counts} \label{apdx:fix-vs-swp}
\vspace{-0.1cm}

To isolate the effect of candidate count, we compare Swp with two variants that generate diverse candidates from the predictions at Fix's operating point.  
For Fix-T, a threshold is applied when converting predictions to integer values: each prediction is rounded up if its fractional part exceeds the threshold and rounded down otherwise.  
To match Swp's candidate count, we evenly sample $H'\!=\!25$ thresholds from $[0,1]$.  
For Fix-B, following DiffILO's inference procedure, we use each prediction as a sampling probability and generate the same number of candidate solutions as Swp.

As shown in \Cref{tab:fixed-variant}, matching the number of candidates does not close the gap to Swp.
Fix-T improves over Fix in several settings but still underperforms Swp across all domains and difficulty tiers.
Fix-B improves over Fix on SC but fails to produce feasible solutions on MIS and CA.
These results suggest that Swp's advantage cannot be explained solely by the number of sampled candidates, as generating the same number of candidates at a fixed operating point still underperforms Swp, underscoring the importance of varying the operating point.

\begin{table}[h]
\centering
\vspace{-0.1cm}
\caption{Comparison of fixed-point variants with Swp under matched candidate counts.}
\vspace{-0.2cm}
\label{tab:fixed-variant}
\small
\renewcommand{\arraystretch}{0.9}
\setlength{\tabcolsep}{5pt}
\begin{tabular}{c rrrr rrrr rrrr}
\specialrule{1pt}{0pt}{2pt}
\multirow{3}{*}[-5pt]{Method} & \multicolumn{4}{c}{MIS} & \multicolumn{4}{c}{CA} & \multicolumn{4}{c}{SC} \\
 \cmidrule[0.5pt](l{0.3em}r{0.4em}){2-5} 
 \cmidrule[0.5pt](l{0.3em}r{0.4em}){6-9} 
 \cmidrule[0.5pt](l{0.3em}r{0.4em}){10-13} 
 & \multicolumn{2}{c}{VH} & \multicolumn{2}{c}{VH2}
 & \multicolumn{2}{c}{VH} & \multicolumn{2}{c}{VH2}
 & \multicolumn{2}{c}{VH} & \multicolumn{2}{c}{VH2} \\
\cmidrule[0.5pt](l{0.3em}r{0.4em}){2-3} 
\cmidrule[0.5pt](l{0.3em}r{0.4em}){4-5} 
\cmidrule[0.5pt](l{0.3em}r{0.4em}){6-7} 
\cmidrule[0.5pt](l{0.3em}r{0.4em}){8-9} 
\cmidrule[0.5pt](l{0.3em}r{0.4em}){10-11} 
\cmidrule[0.5pt](l{0.3em}r{0.4em}){12-13} 
 & FR\,$\uparrow$ & PG\,$\downarrow$ & FR\,$\uparrow$ & PG\,$\downarrow$ & FR\,$\uparrow$ & PG\,$\downarrow$ & FR\,$\uparrow$ & PG\,$\downarrow$ & FR\,$\uparrow$ & PG\,$\downarrow$ & FR\,$\uparrow$ & PG\,$\downarrow$ \\
\specialrule{1pt}{2pt}{2pt}   
Fix & 100 & 7.0 & 99 & 7.2 & 100 & 21.4 & 100 & 21.4 & 100 & 60.5 & 100 & 75.1 \\
Fix-T & 100 & 6.8 & 100 & 6.1 & 100 & 21.4 & 100 & 21.4 & 100 & 51.6 & 100 & 74.8 \\
Fix-B & 0 & 100.0 & 0 & 100.0 & 0 & 100.0 & 0 & 100.0 & 100 & 57.1 & 100 & 64.5 \\
Swp & 100 & 6.5 & 100 & 5.9 & 100 & 20.0 & 100 & 20.3 & 100 & 45.7 & 100 & 57.1 \\
\specialrule{1pt}{2pt}{0pt}
\end{tabular}
\vspace{-0.2cm}
\end{table}

\subsection{Additional solver-acceleration analyses} \label{apdx:exp-solver}
\vspace{-0.1cm}
\subsubsection{Predictions as trust-region centers} \label{apdx:exp-center}
\vspace{-0.1cm}

A predicted solution can remain valuable even if infeasible, provided that it incurs only minor constraint violations and lies in a region near high-quality feasible solutions.
To isolate prediction quality from differences in solver-refinement strategies across methods, we evaluate all predictions under the same trust-region protocol.
To evaluate how effectively each method locates such regions, we use its best solution as the center of a trust region and allow Gurobi to search within its neighborhood.
We increase the trust-region radius $\Delta$ from small to large, which probes how far each prediction deviates from a strong feasible solution, and impose a time limit of 30 seconds per instance.
This time limit excludes the time to produce the solutions\,(TTP) because the experiment concerns the quality of the prediction as a center rather than the speed of producing it.
For each method, the center is selected as the feasible candidate with the best objective value; for LP-R, its single candidate serves as the center.
When no candidate is feasible, DiffILO and LibrAx follow their fallback protocols, selecting the candidate with the lowest loss.
DDIM lacks such a criterion because its supervised loss requires labels that are unavailable at test time.
We therefore select its candidate with the smallest violation, breaking ties by objective value.

\begin{table}[b]
\centering
\vspace{-0.2cm}
\caption{Trust-region search with Gurobi around each method's best solution on the VH2 tier under a 30-second time limit, varying the trust-region radius $\Delta$. Best PG per dataset and $\Delta$ in bold.}
\vspace{-0.2cm}
\label{tab:tr-sweep}
\small
\renewcommand{\arraystretch}{0.9}
\setlength{\tabcolsep}{8pt}
\begin{tabular}{ccrrrrrrrr}
\specialrule{1pt}{0pt}{2pt}
\multirow{2}{*}[-3pt]{Dataset} & \multirow{2}{*}[-3pt]{Method} & \multicolumn{2}{c}{$\Delta=1$} & \multicolumn{2}{c}{$\Delta=5$} & \multicolumn{2}{c}{$\Delta=10$} & \multicolumn{2}{c}{$\Delta=50$} \\
\cmidrule[0.5pt](l{0.3em}r{0.4em}){3-4}
\cmidrule[0.5pt](l{0.3em}r{0.4em}){5-6}
\cmidrule[0.5pt](l{0.3em}r{0.4em}){7-8}
\cmidrule[0.5pt](l{0.3em}r{0.4em}){9-10}
  &   & FR\,$\uparrow$ & PG\,$\downarrow$ & FR\,$\uparrow$ & PG\,$\downarrow$ & FR\,$\uparrow$ & PG\,$\downarrow$ & FR\,$\uparrow$ & PG\,$\downarrow$ \\
\specialrule{1pt}{2pt}{2pt}   
\multirow{4}{*}{MIS-VH2}
& LP-R    & 100 & 99.3  & 100 & 99.2  & 100 & 99.1  & 100 & 98.1 \\
& DDIM    & 0   & 100.0 & 45  & 64.6  & 100 & 21.2  & 100 & 20.2 \\
& DiffILO & 0   & 100.0 & 0   & 100.0 & 0   & 100.0 & 0   & 100.0 \\
& LibrAx  & 100 & \textbf{5.9} & 100 & \textbf{5.8} & 100 & \textbf{5.7} & 100 & \textbf{4.9} \\
\cmidrule[0.5pt](l{0.3em}r{0.4em}){1-10} 
\multirow{4}{*}{CA-VH2}
& LP-R    & 100 & 46.9  & 100 & 45.3  & 100 & 43.5  & 100 & 33.6 \\
& DDIM    & 100 & 32.3  & 100 & 31.5  & 100 & 30.7  & 100 & 26.4 \\
& DiffILO & 0   & 100.0 & 0   & 100.0 & 0   & 100.0 & 0   & 100.0 \\
& LibrAx  & 100 & \textbf{20.0} & 100 & \textbf{19.3} & 100 & \textbf{18.6} & 100 & \textbf{14.9} \\
\cmidrule[0.5pt](l{0.3em}r{0.4em}){1-10} 
\multirow{4}{*}{SC-VH2}
& LP-R    & 0   & 100.0 & 0   & 100.0 & 0   & 100.0 & 100 & 89.7 \\
& DDIM    & 100 & 64.2  & 100 & 64.3  & 100 & 63.2  & 100 & 57.4 \\
& DiffILO & 100 & 62.1  & 100 & 62.1  & 100 & 61.6  & 100 & 56.4 \\
& LibrAx  & 100 & \textbf{56.4} & 100 & \textbf{56.4} & 100 & \textbf{55.6} & 100 & \textbf{48.4} \\
\specialrule{1pt}{2pt}{0pt}
\end{tabular}
\end{table}

\Cref{tab:tr-sweep} shows that LibrAx achieves the best PG at every $\Delta$ within the given time limit.
This indicates that searching around LibrAx's center reaches better solutions compared to the baselines under the same budget of time and $\Delta$.
While DDIM attains a 0\% FR on MIS-VH2 on its own\,(\Cref{tab:main-results}), its feasibility recovers to 45\% at $\Delta=5$ and reaches 100\% at $\Delta=10$.
This suggests that DDIM's predictions on MIS-VH2 lie close to the feasible region.
Nevertheless, its PG still lags behind LibrAx's, implying that an accurate initial prediction matters so that the $\Delta$ budget is spent on improving the objective rather than on recovering feasibility.
Meanwhile, LP-R becomes fully feasible on SC-VH2 only at $\Delta=50$, whereas DiffILO remains infeasible on MIS-VH2 and CA-VH2 even at $\Delta=50$.
On SC-VH2, all three learned methods yield feasible solutions on their own\,(\Cref{tab:main-results}), eliminating the need to expend any $\Delta$ budget on feasibility repair.
LibrAx still leads by 6--9 percentage points at every $\Delta$, demonstrating that its advantage stems from the quality of the center itself.
This tendency empirically echoes Deb's rule\,\Citep{deb2000efficient}: it prioritizes feasible solutions over infeasible ones and favors those with better objective values among feasible solutions.

\subsubsection{Short-budget SCIP warm starts} \label{apdx:exp-scip}
\vspace{-0.1cm}

We further evaluate whether LibrAx can improve SCIP under short time budgets on MIS-VH2 and CA-VH2, where SCIP is a strong short-budget reference, as shown in \Cref{apdx:short-budget}.
Following \Cref{sec:exp-acceler}, we compare standalone SCIP with SCIP warm-started from LibrAx's best candidate\,(Start), as well as with the trust region additionally imposed\,(Start+TR).
For the warm-started variants, LibrAx's inference time is counted toward the 2- and 10-second budgets.
As shown in Table~\ref{tab:scip-warm-start}, Start improves PG over standalone SCIP on both datasets at both budgets.
Start+TR provides further gains, most notably on MIS-VH2 at 10 seconds, reducing PG from 6.6 for standalone SCIP to 4.9.

\begin{table}[h]
\centering
\caption{Short-budget SCIP warm-start results on MIS-VH2 and CA-VH2.
Each entry reports PG\,($\downarrow$).
For Start and Start+TR, LibrAx's inference time is counted toward the time budget.}
\vspace{-0.2cm}
\label{tab:scip-warm-start}
\small
\renewcommand{\arraystretch}{0.9}
\setlength{\tabcolsep}{7pt}
\begin{tabular}{c c r r r}
\specialrule{1pt}{0pt}{2pt}
Dataset & Time limit (s) & SCIP & Start & Start+TR \\
\specialrule{1pt}{2pt}{2pt}
\multirow{2}{*}{MIS-VH2}
& 2  & 7.5  & 5.9  & 5.9 \\
& 10 & 6.6  & 5.7  & 4.9 \\
\specialrule{0.5pt}{2pt}{2pt}
\multirow{2}{*}{CA-VH2}
& 2  & 18.5 & 18.4 & 18.3 \\
& 10 & 18.5 & 17.6 & 17.5 \\
\specialrule{1pt}{2pt}{0pt}
\end{tabular}
\vspace{-0.1cm}
\end{table}

\vspace{-0.1cm}
\subsection{Analysis of independently trained single-head models} \label{apdx:ind-alpha}
\vspace{-0.1cm}

\Cref{tab:ind-alpha} analyzes the independently trained single-head models constituting Ens-$\alpha$.
Each single-head model uses a fixed $\alpha$ and omits strictness conditioning, which is not needed in the single-head setting; all other settings are identical to LibrAx, such as the number of training steps, the penalty-scheduler hyperparameters, and validation-based model selection.
Single heads with large $\alpha$ fail to attain feasibility, and FR increases as $\alpha$ decreases; however, the strictest head\,($\alpha=1$) achieves full feasibility at the cost of poor objective quality.
Ens-$\alpha$, which selects the best solution across the single-head models, improves over the individual models, yielding full feasibility on both domains.

\begin{table}[b]
\centering
\vspace{-0.1cm}
\caption{
Performance of independently trained single-head models with $\alpha$ evenly spaced over $[1,3]$; reported $\alpha$ values are rounded for display.
T-$\tau$ uses the $H\!=\!8$ trained strictness factors, and Swp(8) uses $H'\!=\!8$ sweep values, both matching Ens-$\alpha$ in candidate count.
SR\,(Selection Rate) is the percentage of test instances for which each single-head model is selected by Ens-$\alpha$.
}
\vspace{-0.2cm}
\label{tab:ind-alpha}
\small
\setlength{\tabcolsep}{4.8pt}
\renewcommand{\arraystretch}{0.9}
\begin{tabular}{cc*{8}{c}c*{2}{c}}
\specialrule{1pt}{0pt}{2pt}
\multirow{2}{*}[-3pt]{Dataset} 
& \multirow{2}{*}[-3pt]{Metric} 
& \multicolumn{8}{c}{Single head\,($\alpha$)}
& \multirow{2}{*}[-3pt]{Ens-$\alpha$}
& \multicolumn{2}{c}{LibrAx} \\
\cmidrule[0.5pt](l{0.3em}r{0.4em}){3-10}
\cmidrule[0.5pt](l{0.3em}r{0.4em}){12-13}
& & 3.0 & 2.7 & 2.4 & 2.1 & 1.9 & 1.6 & 1.3 & 1.0
& & T-$\tau$ & Swp(8) \\
\specialrule{1pt}{2pt}{2pt}   

\multirow{3}{*}{MIS-VH}
& FR\,$\uparrow$ & 0 & 0 & 0 & 0 & 60 & 81 & 96 & 100 & 100 & 100 & 100 \\
& PG\,$\downarrow$ & 100.0 & 100.0 & 100.0 & 100.0 & 44.7 & 24.9 & 12.4 & 99.9 & 7.4 & 6.6 & 6.8 \\
& SR\,$\uparrow$ & 0 & 0 & 0 & 0 & 17 & 75 & 8 & 0 & -- & -- & -- \\

\cmidrule[0.5pt](l{0.3em}r{0.4em}){1-13} 

\multirow{3}{*}{CA-VH}
& FR\,$\uparrow$ & 0 & 0 & 0 & 0 & 0 & 35 & 94 & 100 & 100 & 100 & 100 \\
& PG\,$\downarrow$ & 100.0 & 100.0 & 100.0 & 100.0 & 100.0 & 74.5 & 32.5 & 99.1 & 31.3 & 20.3 & 20.9 \\
& SR\,$\uparrow$ & 0 & 0 & 0 & 0 & 0 & 25 & 70 & 5 & -- & -- & -- \\

\specialrule{1pt}{2pt}{0pt}
\end{tabular}
\end{table}

The SR results show that Ens-$\alpha$ exploits complementary solutions from independently trained heads.
On MIS-VH, $\alpha=1.3$, $1.6$, and $1.9$ are selected on 8\%, 75\%, and 17\% of the instances, whereas on CA-VH, $\alpha=1.0$, $1.3$, and $1.6$ are selected on 5\%, 70\%, and 25\%, respectively.
Thus, Ens-$\alpha$ relies on stricter heads on CA than on MIS, consistent with \Cref{fig:spectrum}, where $\tau^*$ on CA lies closer to the maximum strictness $\tau=1$.
This pattern is also consistent with the larger objective-quality sacrifice on CA, where Ens-$\alpha$ attains 31.3 PG, compared with 20.3 for T-$\tau$ and 20.9 for Swp(8).

On both datasets, Ens-$\alpha$ underperforms T-$\tau$ and Swp(8) despite having the same candidate count.
These results suggest that LibrAx's advantage arises not merely from evaluating multiple candidates, but also from jointly learning heterogeneous trade-off heads within a conditioned model.
Joint learning also provides a computational advantage: Ens-$\alpha$ requires $H$ separate training runs and model evaluations at inference, making its training and inference costs scale with $H$, whereas LibrAx learns all trade-off heads within a single model.
Under the same candidate budget, T-$\tau$ also achieves slightly lower PG than Swp(8) on both datasets.
A denser inference sweep, however, further improves performance beyond T-$\tau$\,(\Cref{apdx:H_sensitivity}).


\vspace{-0.1cm}
\subsection{Effect of the number of inference strictness values} \label{apdx:H_sensitivity}
\vspace{-0.1cm}

\Cref{tab:H-sensitivity} examines the effect of varying the number of strictness values $H'$ used in the inference sweep.
Feasibility remains at 100\% across all values of $H'$ on every domain and hardness tier, while a denser sweep generally improves PG. 
Beyond the default $H'\!=\!25$, doubling the number of strictness values to 50 yields only modest additional improvements, indicating diminishing returns from further increasing the candidate pool.

\begin{table}[h]
\centering
\caption{Effect of the number of inference strictness values $H'$. Swp evaluates $H'$ evenly spaced over $[0,1]$, yielding $2H'$ candidates from the two decoders. 
$^\dagger$ denotes the default setting\,($H'=25$).}
\vspace{-0.2cm}
\label{tab:H-sensitivity}
\small
\renewcommand{\arraystretch}{0.9}
\setlength{\tabcolsep}{6pt}
\begin{tabular}{c rrrr rrrr rrrr}
\specialrule{1pt}{0pt}{2pt}
\multirow{3}{*}[-5pt]{\shortstack{Swp\\($H'$)}} & \multicolumn{4}{c}{MIS} & \multicolumn{4}{c}{CA} & \multicolumn{4}{c}{SC} \\
 \cmidrule[0.5pt](l{0.3em}r{0.4em}){2-5} 
 \cmidrule[0.5pt](l{0.3em}r{0.4em}){6-9} 
 \cmidrule[0.5pt](l{0.3em}r{0.4em}){10-13} 
 & \multicolumn{2}{c}{VH} & \multicolumn{2}{c}{VH2}
 & \multicolumn{2}{c}{VH} & \multicolumn{2}{c}{VH2}
 & \multicolumn{2}{c}{VH} & \multicolumn{2}{c}{VH2} \\
\cmidrule[0.5pt](l{0.3em}r{0.4em}){2-3} 
\cmidrule[0.5pt](l{0.3em}r{0.4em}){4-5} 
\cmidrule[0.5pt](l{0.3em}r{0.4em}){6-7} 
\cmidrule[0.5pt](l{0.3em}r{0.4em}){8-9} 
\cmidrule[0.5pt](l{0.3em}r{0.4em}){10-11} 
\cmidrule[0.5pt](l{0.3em}r{0.4em}){12-13} 
 & FR\,$\uparrow$ & PG\,$\downarrow$ & FR\,$\uparrow$ & PG\,$\downarrow$ & FR\,$\uparrow$ & PG\,$\downarrow$ & FR\,$\uparrow$ & PG\,$\downarrow$ & FR\,$\uparrow$ & PG\,$\downarrow$ & FR\,$\uparrow$ & PG\,$\downarrow$ \\
\specialrule{1pt}{2pt}{2pt}   
4 & 100 & 6.7 & 100 & 6.1 & 100 & 20.6 & 100 & 20.8 & 100 & 53.7 & 100 & 68.9 \\
8 & 100 & 6.8 & 100 & 6.1 & 100 & 20.9 & 100 & 21.0 & 100 & 48.2 & 100 & 62.5 \\
16 & 100 & 6.6 & 100 & 6.0 & 100 & 20.2 & 100 & 20.4 & 100 & 46.3 & 100 & 58.0 \\
25$^\dagger$ & 100 & 6.5 & 100 & 5.9 & 100 & 20.0 & 100 & 20.3 & 100 & 45.7 & 100 & 57.1 \\
50 & 100 & 6.5 & 100 & 5.9 & 100 & 19.8 & 100 & 20.1 & 100 & 44.9 & 100 & 56.3 \\
\specialrule{1pt}{2pt}{0pt}
\end{tabular}
\vspace{-0.2cm}
\end{table}

\subsection{Comparison with the soft-constrained variant} \label{apdx:w_soft}
\vspace{-0.1cm}

The W/ Soft variant of \Cref{sec:ablation} replaces the semi-hard constrained loss with a soft-constrained one of the form $\mathcal{L}=\mathcal{L}_{\mathrm{obj}} + \gamma_h \mathcal{L}_{\mathrm{viol}} + \lambda\mathcal{L}_{\mathrm{int}}$, keeping everything else identical.
Per-head weights $\gamma_h$ are evenly spaced on a log scale over $[10^{-1.5}, 10^{1.5}]$, so that the range covers the initial penalty weight $\gamma_0$ of the semi-hard constrained loss.
Concretely, $\gamma_h$ spans from $0.03$ to $31.6$, and $\gamma_0 = 10$.
All $\gamma_h$ follow the same schedule as LibrAx's $\gamma$\,(\cref{eq:curriculum}), monitoring the soft-constrained loss.

\begin{table}[b]
\vspace{-0.1cm}
\centering
\caption{
Comparison of the semi-hard and soft-constrained losses.
All results are reported as mean $\pm$ standard deviation over three training seeds.
W/ Soft replaces LibrAx's semi-hard constrained loss with the soft-constrained variant while keeping the remaining components fixed.
$^*$ indicates a statistically significant difference from LibrAx in PG under a Wilcoxon signed-rank test on per-instance PG averaged across the three training seeds ($p<0.05$).
}
\vspace{-0.2cm}
\label{tab:soft-three-seed}
\small
\setlength{\tabcolsep}{5pt}
\begin{tabular}{cc cc cc cc}
\specialrule{1pt}{0pt}{2pt}
\multirow{2}{*}[-3pt]{Hardness}
& \multirow{2}{*}[-3pt]{Method}
& \multicolumn{2}{c}{MIS}
& \multicolumn{2}{c}{CA}
& \multicolumn{2}{c}{SC} \\
\cmidrule[0.5pt](l{0.3em}r{0.4em}){3-4}
\cmidrule[0.5pt](l{0.3em}r{0.4em}){5-6}
\cmidrule[0.5pt](l{0.3em}r{0.4em}){7-8}
& & FR\,$\uparrow$ & PG\,$\downarrow$
& FR\,$\uparrow$ & PG\,$\downarrow$
& FR\,$\uparrow$ & PG\,$\downarrow$ \\
\specialrule{1pt}{2pt}{2pt}

\multirow{2}{*}{VH}
& W/ Soft
& 100.0 $\pm$ 0.0 & 6.9$^{*}$ $\pm$ 0.0
& 100.0 $\pm$ 0.0 & 21.7$^{*}$ $\pm$ 0.8
& 99.7 $\pm$ 0.5 & 53.1$^{*}$ $\pm$ 1.8 \\
& LibrAx
& 100.0 $\pm$ 0.0 & 6.6 $\pm$ 0.0
& 100.0 $\pm$ 0.0 & 21.0 $\pm$ 0.9
& 100.0 $\pm$ 0.0 & 46.9 $\pm$ 6.2 \\

\cmidrule[0.5pt](l{0.3em}r{0.4em}){1-8}

\multirow{2}{*}{VH2}
& W/ Soft
& 99.3 $\pm$ 0.9 & 6.7$^{*}$ $\pm$ 0.9
& 100.0 $\pm$ 0.0 & 21.4$^{*}$ $\pm$ 0.7
& 100.0 $\pm$ 0.0 & 66.1$^{*}$ $\pm$ 4.3 \\
& LibrAx
& 100.0 $\pm$ 0.0 & 5.9 $\pm$ 0.0
& 100.0 $\pm$ 0.0 & 21.0 $\pm$ 1.1
& 100.0 $\pm$ 0.0 & 62.6 $\pm$ 5.0 \\

\specialrule{1pt}{2pt}{0pt}
\end{tabular}
\vspace{-0.1cm}
\end{table}

\begin{figure}[h!]
    \centering
    \vspace{-0.2cm}

    \begin{subfigure}{0.93\linewidth}
        \centering
        \includegraphics[width=\linewidth]{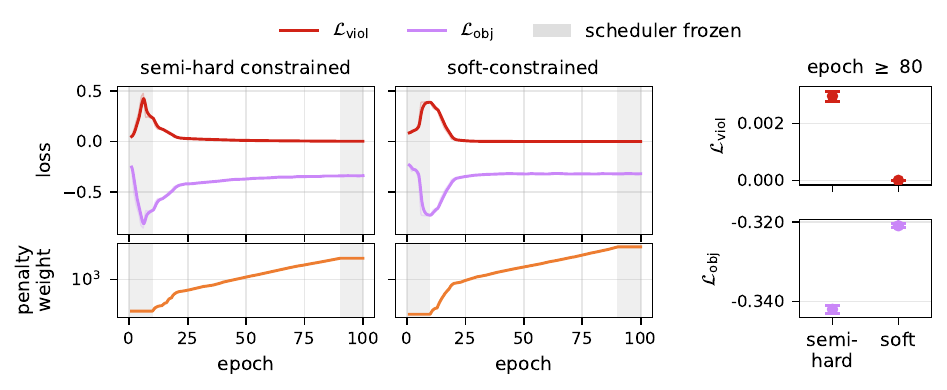}
         \vspace{-0.6cm}
        \caption{MIS-VH}
        \label{fig:soft-dynamics-mis}
    \end{subfigure}

    \vspace{0.1cm}

    \begin{subfigure}{0.93\linewidth}
        \centering
        \includegraphics[width=\linewidth]{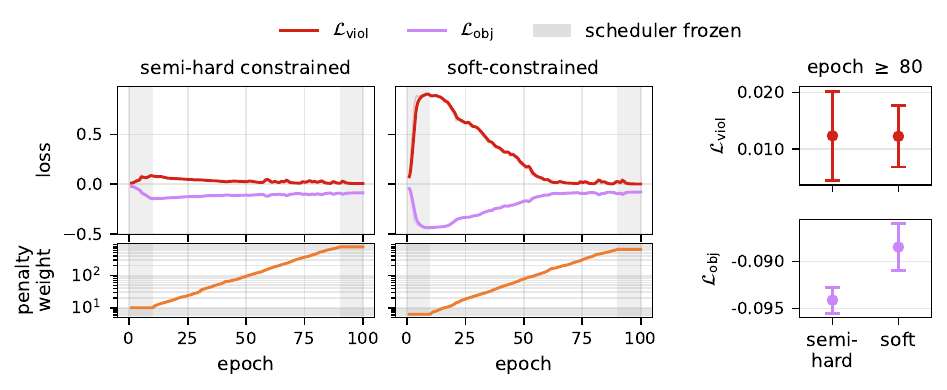}
         \vspace{-0.6cm}
        \caption{CA-VH}
        \label{fig:soft-dynamics-ca}
    \end{subfigure}

    \vspace{0.1cm}

    \begin{subfigure}{0.93\linewidth}
        \centering
        \includegraphics[width=\linewidth]{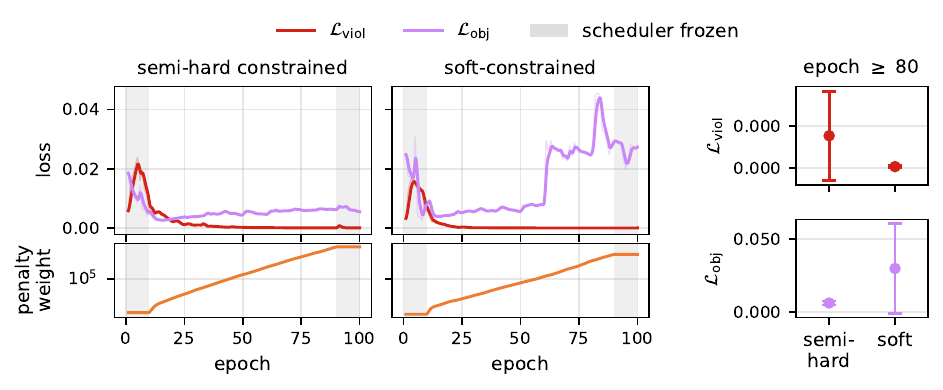}
         \vspace{-0.6cm}
        \caption{SC-VH}
        \label{fig:soft-dynamics-sc}
    \end{subfigure}

    \vspace{-0.2cm}
    \caption{
    Training dynamics of the semi-hard constrained loss\,(LibrAx) and the soft-constrained variant.
    Left and middle: loss terms\,(top) and penalty weight\,(bottom; $\gamma$ for LibrAx, the mean of $\gamma_h$ over heads for the soft-constrained variant).
    Shaded regions mark epochs where the scheduler is frozen.
    Right: loss averaged over the final 20 epochs; mean $\pm$ standard deviation across three seeds.
    }
    \label{fig:soft-dynamics}
\end{figure}

\Cref{fig:soft-dynamics} compares the training dynamics of the two losses on MIS-VH, CA-VH, and SC-VH, averaged over three training seeds.
Toward the end of training, the soft-constrained loss reaches a comparable or lower violation level than the semi-hard constrained loss, but settles at a worse objective loss on all three domains.
This suggests that increasing its penalty weight favors violation reduction at the expense of objective quality, consistent with the penalty-weight dilemma discussed in \Cref{apdx:diffilo-mu}.
In contrast, the semi-hard constrained loss bounds the penalty term and suppresses the objective term under severe violations, making it less susceptible to penalty dominance and excessive repulsion from the constraint boundary.
This interpretation is further supported by the final performance in \Cref{tab:soft-three-seed}, where LibrAx achieves a lower mean PG than the soft-constrained variant across all domains and both hardness tiers over three training seeds.
A Wilcoxon signed-rank test on per-instance PG averaged across the three seeds shows a statistically significant difference in all six settings ($p<0.05$).

The soft-constrained loss controls strictness solely through the penalty weight, requiring the penalty scale itself to represent different feasibility--objective trade-offs.
Our semi-hard constrained loss provides a separate control axis: $\alpha$ governs strictness across trade-off heads\,(\Cref{sec:viol-gated-head}), while $\gamma$ controls overall feasibility pressure and is increased based on training progress\,(\Cref{sec:curriculum}).
Thus, a spectrum of feasibility--objective trade-offs can be learned without assigning a separate penalty weight to each head, reducing reliance on penalty-weight tuning.
Consistent with this, LibrAx uses the same penalty-related configurations across domains\,(\Cref{apdx:curriculum}), 
whereas DiffILO, which adopts the soft-constrained loss, uses domain-specific penalty settings.

\newpage
\subsection{Convergence comparison with ablated variants} \label{apdx:convergence}

\begin{figure}[h]
  \centering
  \includegraphics[width=1.0\textwidth]{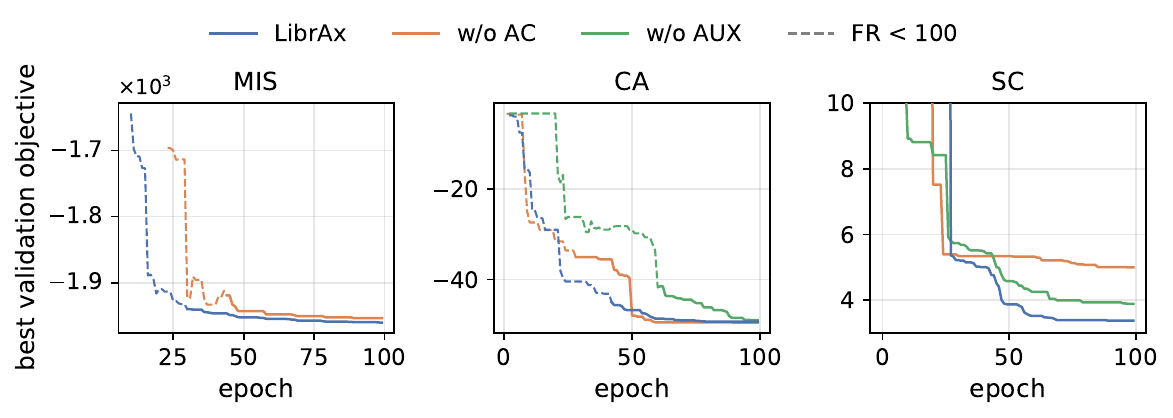}
  \vspace{-0.6cm}
\caption{Best validation objective during training for LibrAx and its ablated variants on the VH tier, averaged over three seeds. The W/o AUX variant is shown for CA and SC only, as the compressed objective coincides with the original on MIS. Dashed segments mark epochs where the validation FR is below 100\%. The $y$-axis on SC is truncated at 10.}
\label{fig:convergence}
\end{figure}

\Cref{fig:convergence} compares the best validation objective over training between LibrAx and the W/o AC and W/o AUX variants of \Cref{sec:ablation}.
Validation objective values are measured on the equilibration-scaled problem\,(\Cref{apdx:instance-features}).
For each run, the curve tracks the best validation objective at each epoch; curves are averaged over three training seeds, and segments are dashed while the validation FR of any seed is below 100\%.
The W/o AC variant is identical to LibrAx, except that the AC layers are replaced by the standard bipartite GNN layers with an enlarged hidden size.
The hidden size is adjusted so that its parameter count (241K on MIS/CA and 133K on SC) is comparable to LibrAx's (220K and 127K) without being smaller.

On MIS and CA, LibrAx reaches its converged objective level earlier than the W/o AC variant, which lags behind at a worse objective before catching up; on MIS, its curve remains above LibrAx's throughout training.
On SC, where LibrAx uses a single AC layer\,(\Cref{tab:hyperparams}), the two architectures are compared with minimal confounding from depth.
There, the variant plateaus at a worse objective, failing to reach LibrAx's final quality within the same training budget.
These convergence gaps demonstrate that the AC layers empirically accelerate training convergence, while \Cref{prop:exact-realization} motivates the message-passing design by showing that the AC layer admits an instantiation that realizes the active-constraint recovery operator.
It is worth noting that fitting solutions with the standard bipartite GNN is known to be parameter-hungry\,\citep{chen2023milp}; see \Cref{sec:related}.


The W/o AUX variant approaches LibrAx's objective level only toward the end of training on CA.
On SC, it plateaus at a worse objective than LibrAx, like the W/o AC variant.
This matches the motivation of \Cref{sec:bi-form}: the compressed objective supplies gradient to small-coefficient variables.
The effect matters on CA and SC, where the ratio of the largest to the smallest nonzero $|c_i|$ within an instance is $3.8 \times 10^{3}$ and $100$ on geometric average, respectively.
MIS is excluded from this analysis since its coefficients are uniform, making the compressed objective coincide with the original.

Overall, both components accelerate training convergence.
This acceleration also leads to a better final validation objective when the training budget cannot compensate for the slower convergence of the ablated variants, as on SC.


\subsection{Hyperparameter sensitivity} \label{apdx:sensitivity}

As shown in \Cref{tab:hyperparams}, all loss-related hyperparameters except the integrality weight $\lambda$ are fixed across domains while maintaining strong performance, suggesting limited sensitivity; thus, $\lambda$ warrants the most attention.
\Cref{tab:lam-sweep} reports a sweep of $\lambda \in \{0.1, 0.3, \ldots, 0.9\}$ on MIS and CA.
On both domains, PG varies only mildly for $\lambda \in [0.3, 0.9]$, and LibrAx outperforms the baselines at all of these values\,(\Cref{tab:main-results}).
At $\lambda = 0.1$, PG degrades to 15.4\% and 48.9\%, respectively.
This degradation is moderate compared with the collapse at $\lambda = 0$, which corresponds to the W/o INT ablated variant in \Cref{sec:ablation}.
This indicates that guiding predictions toward integer values is essential, and $\lambda \ge 0.3$ suffices on both domains in our experiments, though the suitable value may differ across domains.

\begin{table}[h]
\centering
\caption{Sweep of the integrality weight $\lambda$ on MIS and CA. $^\dagger$ denotes the default value\,($\lambda = 0.5$).}
\vspace{-0.2cm}
\setlength{\tabcolsep}{9pt}
\renewcommand{\arraystretch}{0.9}
\label{tab:lam-sweep}
\small
\begin{tabular}{ccccccc}
\specialrule{1pt}{0pt}{2pt}
\multirow{2}{*}[-3pt]{Dataset} & \multirow{2}{*}[-3pt]{Metric} & \multicolumn{5}{c}{$\lambda$} \\
\cmidrule[0.5pt](l{0.3em}r{0.4em}){3-7} 
 & & 0.1 & 0.3 & 0.5$^\dagger$ & 0.7 & 0.9 \\
\specialrule{1pt}{2pt}{2pt}   
\multirow{2}{*}{MIS-VH} & FR\,$\uparrow$  & 94 & 100 & 100 & 100 & 100 \\
 & PG\,$\downarrow$ & 15.4 & 7.5 & 6.5 & 7.0 & 7.3 \\
\cmidrule[0.5pt](l{0.3em}r{0.4em}){1-7} 
\multirow{2}{*}{CA-VH} & FR\,$\uparrow$  & 100 & 100 & 100 & 100 & 100 \\
 & PG\,$\downarrow$  & 48.9 & 21.1 & 20.0 & 21.1 & 23.3 \\
\specialrule{1pt}{2pt}{0pt}
\end{tabular}
\end{table}

\subsection{Extension to general integer variables}
\label{apdx:exp-integer}

Most ILP solution predictors focus on binary variables\,\citep{PAS, huang2024contrastive, kdd_complete, liu2025apollo, iclr_complete}.
For instance, DDIM and DiffILO, our baselines, are formulated for binary variables and do not apply to general integer variables: DDIM restricts its formulation to $\rvx \in \{0,1\}^n$, and DiffILO relies on a relaxed Bernoulli distribution.
In contrast, LibrAx's components are not tied to binary variables: the AC layer and the semi-hard constrained loss are both defined for general integer variables.
To test this applicability, we evaluate on Middle-Mile Consolidation Network\,(MMCN)~\citep{greening2023lead}, a real-world domain from Distributional MIPLIB with general integer variables\,(\Cref{tab:instance-sizes}).
We compare against LP-R and SCIP-R, where SCIP-R denotes SCIP's LP rounding heuristic with infeasibility recovery.
For general integer variables, the decoder activation $\sigma$ is softplus without clamping\,(\Cref{apdx:Attention}), as all general integer variables in MMCN have bounds $[0, \infty)$.
Hyperparameters follow SC-VH\,(\Cref{apdx:setup}), except $\lambda = 0.9$, the hidden size $d = 64$, and $300$ training epochs.

\Cref{tab:integer} shows that LibrAx reaches 99\% and 100\% FR on MMCN at the Medium and Hard tiers, respectively.
In contrast, LP-R finds no feasible solution on either tier, while SCIP-R attains only 40\% and 5\% FR, respectively, despite its infeasibility recovery.
This contrasts with the MIS, CA, and SC results in \Cref{tab:short-budget}, where SCIP-R attains 100\% feasibility despite poor PG, suggesting that even attaining feasibility alone is nontrivial on MMCN, before considering the additional challenge of balancing feasibility with objective quality.
We additionally compare Gurobi and SCIP under budgets matched to LibrAx's total inference time.
As shown in \Cref{tab:integer}, Gurobi\,(MT) attains 100\% FR and lower PG than LibrAx on both tiers, whereas SCIP\,(MT) also reaches 100\% FR but retains a PG of 100.0.
Although Gurobi\,(MT) outperforms LibrAx on MMCN under the matched budgets, these results extend our evaluation to a setting where a rounding heuristic with infeasibility recovery struggles and further support LibrAx's applicability to general integer variables.

\begin{table}[h]
\centering
\caption{Results on the Medium and Hard tiers of MMCN, which contains general integer variables.
SCIP-R denotes SCIP's LP rounding heuristic with infeasibility recovery.
MT denotes a matched-time run, where the solver's time limit is set to LibrAx's total inference time, 0.035\,s on Medium and 0.038\,s on Hard.}
\vspace{-0.2cm}
\label{tab:integer}
\small
\setlength{\tabcolsep}{9pt}
\begin{tabular}{c cc cc}
\specialrule{1pt}{0pt}{2pt}
\multirow{2}{*}[-3pt]{Method}
& \multicolumn{2}{c}{Medium}
& \multicolumn{2}{c}{Hard} \\
\cmidrule[0.5pt](l{0.3em}r{0.4em}){2-3}
\cmidrule[0.5pt](l{0.3em}r{0.4em}){4-5}
& FR\,$\uparrow$ & PG\,$\downarrow$
& FR\,$\uparrow$ & PG\,$\downarrow$ \\
\specialrule{1pt}{2pt}{2pt}
LP-R    & 0  & 100.0 & 0   & 100.0 \\
SCIP-R  & 40 & 81.5  & 5   & 97.8 \\
LibrAx  & 99 & 65.7  & 100 & 66.3 \\
\specialrule{0.5pt}{2pt}{2pt}
Gurobi\,(MT) & 100 & 20.8  & 100 & 38.8 \\
SCIP\,(MT)   & 100 & 100.0 & 100 & 100.0 \\
\specialrule{1pt}{2pt}{0pt}
\end{tabular}
\end{table}

There remains room for improvement in solution quality, which we attribute to two factors.
First, the decoder is shared across variable types in this experiment, so a single decoder must serve the sigmoid scale of binary variables and the unbounded scale of general integer variables.
Second, MMCN lies outside the scope of \Cref{prop:exact-recovery}: its general integer variables have no finite upper bounds, so predictions are not confined to a bounded box.
This experiment thus serves as a stress test beyond the setting the theory covers, yet these feasibility rates suggest that our loss retains most of its effectiveness rather than failing outright.
Designing dedicated decoders for each variable type and deriving implied variable bounds to close this gap is beyond the scope of this applicability test, and we leave improving LibrAx on general integer variables for future work.

\section{Broader overview of ML for ILP}\label{apdx:related}

Learning-based approaches to ILP fall into two complementary lines, differing in what is learned.
The first learns decisions within the solving process, e.g., for cut selection~\citep{tang2020reinforcement, paulus2022learning}, variable selection~\citep{khalil2016learning, alvarez2017machine, gasse2019exact, gupta2020hybrid, kuang2024rethinking}, and node selection~\citep{he2014learning, labassi2022learning} in the branch-and-bound loop, or through learned large neighborhood search~\citep{song2020general, sonnerat2021learning, wu2021learning, huang2023searching, liu2024mixed}.
The second learns the solution itself: a predictor directly outputs a candidate solution, serving as a learned primal heuristic.
Most predictors are supervised: they imitate near-optimal target solutions collected by solver runs~\citep{nair2020solving, yoon2022confidence, PAS, huang2024contrastive, kdd_complete, liu2025apollo}, and refine the prediction with hard fixing~\citep{nair2020solving, yoon2022confidence} or a trust-region search around the prediction~\citep{PAS, huang2024contrastive, liu2025apollo, iclr_complete}.
Obtaining these labels is itself expensive: near-optimal targets may require running Gurobi with a time limit of one hour~\citep{PAS, huang2024contrastive}, and training requires hundreds of such instances.
This cost grows further with instance size, limiting practicality on large NP-hard problems~\citep{canturk2024scalable}.
\citet{lee2026rlsph} propose a label-free alternative and position it as complementary to solution predictors, as it iteratively explores feasible solutions rather than predicting variable values directly.


Another line removes the need for labels entirely, directly optimizing a differentiable surrogate of the problem itself.
Penalty-based unsupervised losses were studied for specific CO problems~\citep{karalias2020erdos, schuetz2022combinatorial, wang2023unsupervised, gaile2022unsupervised}.
\citet{iclr_complete} brought this paradigm to ILP, directly optimizing the ILP objective with a weighted violation penalty.
These losses are all soft-constrained: feasibility is enforced only by letting an additive penalty outweigh the objective, leaving them prone to the penalty-weight dilemma.
Moreover, the trade-off between the two goals is fixed once training ends.
LibrAx differs in both respects.
Its gated penalty remains bounded for any penalty weight, yet the global minimizers of its offset form round to ILP optima above a finite threshold\,(\Cref{prop:exact-recovery}).
Its strictness conditioning further exposes the trade-off as a spectrum controllable at inference.

\end{document}